\pdfoutput=1

\documentclass[10pt,twocolumn,letterpaper]{article}

\usepackage[pagenumbers]{cvpr} %

\ifdefined\pdfsuppressptexinfo\pdfsuppressptexinfo=-1\fi

\usepackage{cuted} %

\usepackage{currfile} %

\usepackage{caption} %
\usepackage{multirow} %
\makeatletter\@secpenalty=0\makeatother %
\makeatletter
\renewcommand\paragraph{\@startsection{paragraph}{4}{\z@}{8pt \@plus 2pt \@minus 1pt}{-1em}{\normalfont\normalsize\bfseries}}
\makeatother

\usepackage{xspace}
\newcommand{\paper}{MaskWM\xspace}

\definecolor{ourscolor}{RGB}{58,85,180}
\colorlet{oursrowcolor}{ourscolor!16}
\colorlet{refrowcolor}{gray!12}
\makeatletter
\newcommand{\bandrow}[1]{\noalign{{\color{#1}\hrule\@height\dimexpr\ht\@arstrutbox+\dp\@arstrutbox\relax}\vskip-\dimexpr\ht\@arstrutbox+\dp\@arstrutbox\relax}}
\makeatother
\newcommand{\oursrow}{\bandrow{oursrowcolor}}

\definecolor{cvprblue}{rgb}{0.21,0.49,0.74}
\usepackage[pagebackref,breaklinks,colorlinks,allcolors=cvprblue]{hyperref}

\title{MaskWM: Object-Centric World Modeling via Mask-Derived Geometry}

\author{%
Kyungrae Kang$^{1}$\quad
Hyunuk Shin$^{1}$\quad
Dongwon Kim$^{2}$\quad
Suha Kwak$^{1}$\\[0.3em]
$^{1}$POSTECH\qquad
$^{2}$KAIST
}

\begin{document}
\maketitle
\begin{abstract}
A key question in visual world modeling is how to represent objects to predict their motion and interactions.
Many object-centric world models encode geometry implicitly in learned slots or estimate explicit geometric attributes with learned encoders.
We introduce \paper, an object-centric world model that constructs one state for each tracked object from the masks of a frozen segmentation model.
Each state combines explicit 5D geometry computed from the moments of the object's mask---capturing center, size, orientation, and elongation---with appearance features pooled within the same mask from a frozen visual encoder.
A causal tracker maintains object correspondence across frames, and a Transformer-based dynamics predictor, trained without image reconstruction, autoregressively forecasts per-step changes in geometry and appearance.
Compared with the evaluated object-centric world models, \paper reduces object-center trajectory error on synthetic and real-world videos, improves foreground mask overlap in future frames, and achieves higher accuracy on predictive questions in physical reasoning benchmarks.
Ablations show that mask-derived geometry substantially reduces trajectory error and complements appearance features in physical reasoning.
\end{abstract}

\section{Introduction}
\label{sec:intro}

Visual world models aim to predict how a scene evolves from visual observations, supporting physical reasoning~\cite{yi2020clevrer,qi2021rpin,ding2021vrdp} and planning~\cite{ha2018worldmodels,hafner2025dreamerv3,zhou2025dinowm}.
In multi-object scenes, this requires modeling individual object motion and physical interactions such as collisions~\cite{battaglia2016interaction,kipf2020cswm}.
Whether a rolling ball strikes a tilted block, for example, depends on their positions, sizes, relative motion, and the block's orientation.
The choice of object representation is therefore central to modeling these dynamics.

World models differ in what they represent and predict as the state of a scene.
Patch-based approaches predict patch features on a spatial grid~\cite{zhou2025dinowm,baldassarre2025dinoworld,assran2025vjepa2}.
Object-centric approaches instead aim to represent individual objects as latent states and roll those states out over time~\cite{wu2023slotformer,villarcorrales2023ocvp,nam2026cjepa}.
A common form of such a state is the slot, a latent vector learned to represent an individual object~\cite{locatello2020slot,kipf2022savi,zadaianchuk2023videosaur}.
In practice, however, a single learned slot can represent multiple objects~\cite{weis2021benchmarking}.
When two objects share a slot, the predictor has no distinct state for each object to update during rollout.
Particle-based models use spatially localized latent representations called particles, and several particles can represent parts of the same object~\cite{daniel2022dlp,daniel2026lpwm}.
In both cases, the predicted states need not correspond one-to-one to objects.

Even when objects are represented individually, typical slot-based predictors roll out learned latent vectors in which geometric properties such as position and size remain implicit~\cite{wu2023slotformer,villarcorrales2023ocvp,nam2026cjepa}.
Prior work uses object geometry in different ways: learned kinematic estimates serve as inputs for predicting future slots~\cite{song2025ock}, and particle-based models roll out states with explicit position and scale components~\cite{daniel2024ddlp,daniel2026lpwm}.
This motivates measuring the geometry of each object directly from the image region that the object occupies and predicting this geometry, together with appearance, as part of the object's future state.

We introduce \paper, an object-centric world model that constructs one state for each tracked object from its mask, with the geometry computed from that mask as an explicit component of the state.
We segment objects in the observed frames with frozen SAM~3~\cite{carion2026sam3}, without task-specific fine-tuning, and link them across frames with a causal tracker.
From the low-order image moments~\cite{hu1962visual} of each object's binary mask, we compute its center, size, orientation, and elongation in the image plane and encode them as a 5D geometric vector.
We also pool features from a frozen DINOv3 encoder~\cite{simeoni2026dinov3} within the same mask and combine them with the geometry into a single object state.
Given the object states extracted from the observed frames, a Transformer-based dynamics predictor forecasts per-step changes in each object's geometry and appearance, which are added to the current object states for autoregressive rollout.
During training, the updated states are compared with object states extracted from future frames, without an image reconstruction loss.

Across synthetic benchmarks~\cite{yi2020clevrer,bakhtin2019phyre}, \paper achieves lower object-center error than object-centric baselines.
In a long-horizon rollout evaluation, the foreground masks derived from the geometry predicted by \paper also overlap the reference masks more than those of the slot-based baselines do.
In real-world videos~\cite{kim2026gsphysics}, \paper achieves lower trajectory error on moving objects than the learned baselines and both zero-velocity and constant-velocity baselines.
On physical reasoning benchmarks~\cite{yi2020clevrer,chen2022comphy}, \paper achieves higher accuracy on predictive questions than object-centric baselines.
In summary, our contributions are as follows:
\begin{itemize}
    \item We construct one state per tracked object, combining explicit 2D geometry computed from mask moments with appearance features pooled within the same mask.
    \item We train a dynamics predictor to roll out object states autoregressively by predicting per-step changes in geometry and appearance, using future object states as targets without an image reconstruction loss.
    \item We evaluate \paper on object dynamics prediction in synthetic and real-world videos and on physical reasoning, and show through ablations that explicit geometry substantially reduces trajectory error and complements appearance.
\end{itemize}

\section{Related work}
\label{sec:related}

\begin{figure*}[t]
  \centering
  \includegraphics[width=\linewidth]{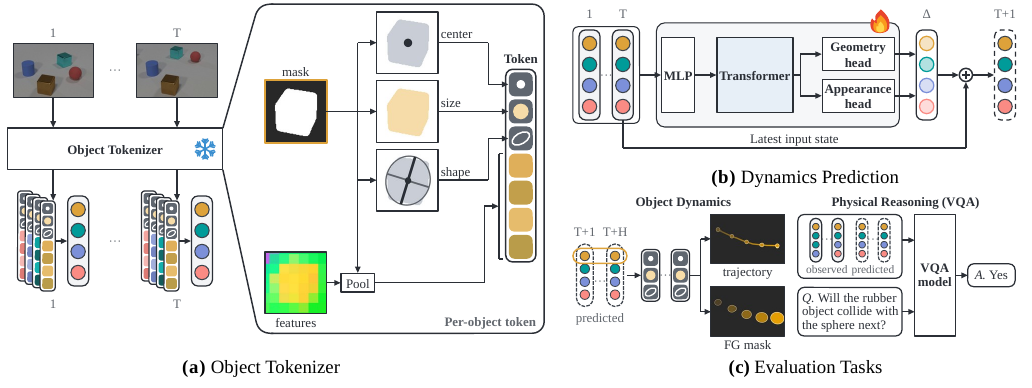}
  \caption{\textbf{Overview of \paper.}
  \textbf{(a)} The frozen object tokenizer links SAM~3 masks across the observed frames.
  Each object token combines geometry computed from mask moments with appearance features obtained by mask-weighted average pooling of DINOv3 features (Pool).
  \textbf{(b)} A trainable Transformer-based predictor uses separate heads to predict changes in geometry and appearance.
  These changes are added to the corresponding components of the latest input state ($\oplus$), and the resulting tokens are fed back for autoregressive rollout.
  \textbf{(c)} Predicted geometry provides object-center trajectories and elliptical foreground masks.
  For physical reasoning, ALOE~\cite{ding2021aloe} uses observed object tokens, with predicted tokens included only for predictive questions.}
  \label{fig:method}
\end{figure*}

\subsection{Latent representations for world models}
Reconstruction-based world models learn a latent representation with an objective that includes image reconstruction, and they model dynamics in this latent space~\cite{ha2018worldmodels,hafner2025dreamerv3}.
To avoid pixel reconstruction, other approaches predict future states in the feature space of a frozen pretrained encoder.
DINO-WM~\cite{zhou2025dinowm} and DINO-world~\cite{baldassarre2025dinoworld} use DINOv2~\cite{oquab2024dinov2} as this encoder and predict future patch features on a spatial grid.
V-JEPA 2-AC~\cite{assran2025vjepa2} post-trains an action-conditioned predictor on top of a frozen V-JEPA 2 encoder.
PLDM~\cite{sobal2025pldm} and LeWorldModel~\cite{maes2026lewm} instead learn the representation and the predictor jointly with joint-embedding predictive objectives.
These models predict states defined over grid locations or the whole observation rather than over individual objects.
C-SWM~\cite{kipf2020cswm} instead represents a scene as a set of object-level latents and models the interactions among them with a graph neural network~\cite{battaglia2016interaction}.

\subsection{Slot-based representations and dynamics}
Slot Attention~\cite{locatello2020slot}, SAVi~\cite{kipf2022savi}, and VideoSAUR~\cite{zadaianchuk2023videosaur} decompose a scene into a set of object-centric latent vectors, or slots.
Dyn-O~\cite{wang2025dyno} uses SAM~2~\cite{ravi2025sam2} masks as attention masks to guide each slot toward one object during representation learning and phases out this guidance as training proceeds.
In \paper, masks are instead used to construct the object states themselves.
SlotFormer~\cite{wu2023slotformer} predicts future slots autoregressively with a Transformer.
OCVP~\cite{villarcorrales2023ocvp} separates temporal attention over the history of each slot from relational attention among slots.
C-JEPA~\cite{nam2026cjepa} masks object slots in past frames and trains the model to recover them while also predicting future slots.
These slot-based predictors operate in a learned latent space, where position, size, and orientation are not represented as explicit variables of the predicted state.
Closer to our use of geometry, ISA~\cite{biza2023isa} computes each slot's position and scale from its attention weights, with rotation added in its ISA-TSR variant, and uses them to define a slot-centric reference frame for pose-invariant object discovery, rather than as state variables whose future values are predicted.

\subsection{Explicit object states for dynamics}
Dynamics modeling with explicit object states has often been studied in generative scene models~\cite{jiang2020scalor,lin2020gswm,kossen2020stove,daniel2024ddlp}, which infer object variables such as positions and scales under objectives that include image reconstruction.
Other approaches derive object-level inputs from bounding boxes or object detections and use them for dynamics prediction and physical reasoning~\cite{qi2021rpin,yi2020clevrer,chen2021dcl,ding2021vrdp}.

Several recent world models make object geometry or kinematics explicit.
OCK~\cite{song2025ock} estimates the position, velocity, and acceleration of each object with a learned kinematics encoder and uses them as conditioning inputs, while the latent slots remain the prediction target.
In LPWM~\cite{daniel2026lpwm}, positions and scales are part of the predicted particle states, and the particle representation is learned with an objective that includes reconstruction.
MOSH-WM~\cite{wang2026moshwm} rolls out a phase state derived from slot-mask statistics and maintains a separate visual context for decoding.
\paper combines geometry computed directly from each tracked object's mask moments with mask-pooled appearance and rolls out both components in the same object state.

\section{Method}
\label{sec:method}

Given a context of RGB frames, \paper predicts the future states of objects tracked in the last observed frame.
As shown in \cref{fig:method}, we link instance masks across the observed frames and build one object state (token) for each valid track at each observed step (\cref{sec:perception}).
Each token combines explicit 2D geometry computed from the moments of the object's mask with appearance features pooled within the same mask (\cref{sec:geometry,sec:tokens}).
The dynamics predictor forecasts per-step changes in geometry and appearance and applies them to roll out object states autoregressively (\cref{sec:predictor}).
We train the predictor using object tokens extracted from future frames as targets (\cref{sec:training}).

\paragraph{Problem formulation.}
Given $T$ observed RGB frames indexed from $1$ to $T$, we predict future object tokens for steps $T+1$ through $T+H$.
At each observed step $t$, the scene is represented by $K$ indexed object slots, each of which is either assigned to a tracked object or empty, and we write $X_t=(x_{t,k})_{k=1}^{K}$ for the array of their tokens.
For an occupied slot $k$ at step $t$, its token is $x_{t,k}=[g_{t,k};f_{t,k}]\in\mathbb{R}^{5+D_f}$, where $g_{t,k}$ is the object's 5D geometry computed from mask moments and $f_{t,k}$ is its $D_f$-dimensional mask-pooled appearance feature.
The binary slot-validity mask $V_t=(v_{t,1},\dots,v_{t,K})\in\{0,1\}^{K}$ indicates which slots hold an object at step $t$: $v_{t,k}=1$ if slot $k$ is occupied and $v_{t,k}=0$ otherwise.
The world model $F_\psi$ takes the tokens and slot-validity masks from steps $1$ to $T$ and predicts the future object tokens:
\begin{equation}
  \hat{X}_{T+1:T+H}=F_\psi\left(X_{1:T},\,V_{1:T}\right).
  \label{eq:problem}
\end{equation}
Here, $F_\psi$ denotes the full $H$-step rollout obtained by repeatedly applying a one-step predictor with learnable parameters $\psi$ (\cref{sec:predictor}).
We roll out only the slots that are valid at step $T$, \ie, those with $v_{T,k}=1$.

\subsection{Object segmentation and tracking}
\label{sec:perception}

We use frozen SAM~3~\cite{carion2026sam3} to obtain instance masks and frozen DINOv3~\cite{simeoni2026dinov3} to extract patch features for object appearance and tracking.

\paragraph{Segmentation.}
We apply the SAM~3 image model independently to each frame with a single text prompt across all datasets.
We keep proposals above a confidence threshold and apply mask non-maximum suppression.

\paragraph{Tracking.}
A separate tracker links per-frame SAM~3 masks to existing tracks via Hungarian matching~\cite{kuhn1955hungarian}, using only current and past frames.
Each track is represented by its most recently matched detection.
We define mask size as the square root of mask area.
The spatial cost $a$ combines one minus mask IoU with the center distance divided by the track's mask size and then clipped.
A second cost $b$ combines the cosine distance between mask-pooled DINOv3 features, the absolute difference in log mask size, and the center distance normalized by the image diagonal.
A pair is eligible for matching if its mask IoU is sufficiently high, its unclipped track-normalized center distance is sufficiently small, or $b$ does not exceed a threshold $\tau$.
For eligible pairs, we compute the association cost as
\begin{equation}
  \mathcal{C} = b + \min\left(1, \frac{b}{\tau}\right)a.
  \label{eq:assoc_cost}
\end{equation}
Pairs with low $b$ can remain eligible even at low mask overlap and receive a smaller spatial penalty.
The resulting tracks establish correspondence between object tokens across frames (\cref{sec:tokens}).
We provide the full association rule, tracker settings, and a sensitivity analysis in the supplementary material.

\subsection{Explicit geometry from mask moments}
\label{sec:geometry}

Image moments are classical shape descriptors~\cite{hu1962visual}, and we use them to represent the 2D geometry of each object mask.
Given the binary mask $M$ of an object with pixel coordinates $(x_i,y_i)$, its area is $A=\sum_i M_i$, and its centroid $(c_x,c_y)=\frac{1}{A}\sum_i M_i\,(x_i,y_i)$ serves as the object center.
We also use the second-order central moments $\mu_{ab}=\sum_i M_i\,(x_i-c_x)^a(y_i-c_y)^b$ with $a+b=2$.
The geometric state of the object in the image plane is
\begin{equation}
  \begin{gathered}
    g = [\,c_x,\ c_y,\ \log\sqrt{A},\ q_x,\ q_y\,],\\
    (q_x,q_y) = \alpha\,(\cos 2\theta,\ \sin 2\theta),
  \end{gathered}
  \label{eq:geometry}
\end{equation}
where $\alpha$ is the elongation computed from each mask and sets the magnitude of $(q_x,q_y)$.
Let $\lambda_1\geq\lambda_2$ be the eigenvalues of the covariance matrix of the foreground pixel coordinates.
For $\lambda_1+\lambda_2>0$, $\alpha=(\lambda_1-\lambda_2)/(\lambda_1+\lambda_2)$, ranging from $0$ for isotropic to $1$ for line-like masks.
For $\lambda_1>\lambda_2$, the principal axis is defined, and $\theta$ gives its direction as the orientation of the eigenvector associated with $\lambda_1$, measured from the image $x$-axis modulo $\pi$.
The vector $q$ is a moment-based shape descriptor that jointly encodes the mask's principal-axis orientation and elongation.

\paragraph{Size.}
We define the size of a mask as $\sqrt{A}$, a representative scale of the mask in the image plane derived from its area: when a mask is scaled uniformly in both image directions, $\sqrt{A}$ is multiplied by the scaling factor, whereas $A$ is multiplied by its square.
The geometric state $g$ stores the logarithm of this size, $\log\sqrt{A}$.
The change in log size depends only on the area ratio, $\Delta\log\sqrt{A}=\tfrac{1}{2}\log(A_{t+1}/A_t)$.

\paragraph{Orientation and elongation.}
Regressing $\theta$ directly is problematic: a scalar angle jumps at the boundary of its range, and the principal axis is undefined for isotropic masks ($\lambda_1=\lambda_2$).
Since the principal axis is undirected, $\theta$ and $\theta+\pi$ describe the same axis.
The doubled-angle vector $(\cos 2\theta,\sin 2\theta)$ maps both angles to the same vector and varies continuously across the boundary of the angle range.
Scaling this vector by $\alpha$ addresses isotropic masks: as a mask becomes more isotropic, $q$ approaches zero.
We compute $q$ directly from the central moments,
\begin{equation}
  (q_x,q_y)=\frac{(\mu_{20}-\mu_{02},\ 2\mu_{11})}{\mu_{20}+\mu_{02}}.
  \label{eq:double_angle}
\end{equation}
For a mask with at least two foreground pixels, the denominator is positive, and \cref{eq:double_angle} is equivalent to the $2\theta$ representation in \cref{eq:geometry} if $\lambda_1>\lambda_2$ and gives $q=(0,0)$ for an isotropic mask without requiring the angle of the principal axis.
For a single-pixel mask, the denominator is zero, and we set $q=(0,0)$.

From the predicted geometry, we construct an elliptical approximation of each object and use it to evaluate mask overlap in \cref{sec:dynamics}.
The geometry stored in each token is normalized: centers are divided by a fixed image-size constant and $\log\sqrt{A}$ is standardized, whereas $q$ is used as is, since $\lVert q\rVert_2\le1$ for $q$ computed from a mask; the exact constants are given in the supplementary material.

\subsection{Appearance features and object tokens}
\label{sec:tokens}

\begin{table*}[t]
\centering
\small
\setlength{\tabcolsep}{4pt}
\caption{\textbf{Physical reasoning on CLEVRER and ComPhy.}
We report VQA accuracy (\%) on the validation splits.
Desc., Expl., Pred., CF, and Fact.\ denote descriptive, explanatory, predictive, counterfactual, and factual questions, respectively.
\textit{opt.} and \textit{que.} denote per-option and per-question accuracy, respectively.
All other columns report per-question accuracy.
\textit{Overall} includes all question types.}
\label{tab:vqa_clevrer_comphy}
\begin{tabular*}{\textwidth}{@{\extracolsep{\fill}}l cccccccc cccccc@{}}
\toprule
 & \multicolumn{8}{c}{\textbf{CLEVRER}} & \multicolumn{6}{c}{\textbf{ComPhy}} \\
\cmidrule(lr){2-9}\cmidrule(lr){10-15}
\multirow{2}{*}{\textbf{Model}} & \multirow{2}{*}{\textbf{Overall}} & \multirow{2}{*}{\textbf{Desc.}}
 & \multicolumn{2}{c}{\textbf{Expl.}} & \multicolumn{2}{c}{\textbf{Pred.}} & \multicolumn{2}{c}{\textbf{CF}}
 & \multirow{2}{*}{\textbf{Overall}} & \multirow{2}{*}{\textbf{Fact.}}
 & \multicolumn{2}{c}{\textbf{Pred.}} & \multicolumn{2}{c}{\textbf{CF}} \\
\cmidrule(lr){4-5}\cmidrule(lr){6-7}\cmidrule(lr){8-9}\cmidrule(lr){12-13}\cmidrule(lr){14-15}
 & & & opt. & que. & opt. & que. & opt. & que.
 & & & opt. & que. & opt. & que. \\
\midrule
SlotFormer (S) & 79.44 & 85.22 & 92.84 & 80.96 & 83.66 & 70.79 & 79.28 & 47.29 & 42.3 & 47.0 & 56.6 & 29.9 & 63.8 & 40.1 \\
OCVP-Seq (S)   & 83.11 & 87.85 & 94.38 & 85.37 & 86.34 & 75.52 & 83.21 & 56.06 & 43.1 & 47.8 & 57.2 & 31.1 & 64.1 & 41.1 \\
C-JEPA (S)     & 83.88 & 87.81 & 95.34 & 87.27 & 87.46 & 77.25 & 85.16 & 60.19 & 42.3 & 46.1 & 58.2 & 32.8 & 64.0 & 40.5 \\
C-JEPA (V)     & 89.40 & 92.84 & 96.62 & 90.74 & 93.03 & 86.93 & 88.67 & 68.81 & 44.1 & 46.9 & 58.7 & 33.3 & 66.3 & \textbf{43.4} \\
\midrule
\oursrow \textbf{\paper} & \textbf{91.54} & \textbf{94.31} & \textbf{97.83} & \textbf{94.00} & \textbf{96.82} & \textbf{93.90} & \textbf{89.87} & \textbf{72.11} & \textbf{46.9} & \textbf{52.6} & \textbf{61.8} & \textbf{38.4} & \textbf{66.6} & \textbf{43.4} \\
\bottomrule
\end{tabular*}
\end{table*}

Geometry captures the spatial properties of an object, namely its position, size, and coarse shape, but not appearance information such as color or texture.
We obtain this information as a weighted average of frozen DINOv3 patch features, where each patch is weighted according to its coverage by the mask.
Let $\phi_j$ be the feature of patch $j$ and $\rho_j\in[0,1]$ the fraction of patch $j$ covered by the mask.
The pooled feature is
\begin{equation}
  \tilde{f}=\sum_j w_j\,\phi_j,\qquad w_j=\frac{\rho_j^2}{\sum_i \rho_i^2},
  \label{eq:appearance}
\end{equation}
where squaring the coverage gives relatively smaller weights to patches with low coverage.
To reduce the number of appearance components predicted at each rollout step, we project $\tilde{f}$ onto the leading $D_f$ principal components to obtain the appearance feature $f$.
We use a single fixed PCA projection across all benchmarks, fit once on DINOv3 patch features from a separate video dataset~\cite{greff2022kubric}.

Each tracked object at step $t$ thus yields a token $x_{t,k}=[g_{t,k};f_{t,k}]$ that combines the geometry of \cref{sec:geometry} with this appearance feature.
Tracks are assigned to slots in order of first appearance, and each track stays in the same slot across frames.

\subsection{Object dynamics prediction}
\label{sec:predictor}

\paragraph{Token embedding.}
A two-layer MLP shared across slots and time embeds each token, and we add a sinusoidal temporal positional encoding but no slot-index embeddings, which would tie the predictor to the arbitrary slot order.
Since the prediction heads are also shared across slots and the attention mask depends only on time steps and slot validity, the predictor is permutation equivariant: permuting the slots consistently over time, together with their validity, permutes its predictions in the same way.

\paragraph{Joint spatio-temporal attention.}
A Transformer~\cite{vaswani2017attention} encoder processes all $T\times K$ tokens of the current window as one sequence with block-causal attention: each token attends to the tokens at the same and earlier time steps, and the validity masks of the current window, $V_{1:T}$ in \cref{eq:problem} for the first prediction, exclude invalid slots as keys.
The same layers thus model both object interactions and temporal dynamics, without separate spatial and temporal modules.

\paragraph{Residual state prediction.}
Separate two-layer MLP heads for geometry and appearance, shared across slots, map the layer-normalized outputs at the last time step $t$ of the current window to their per-step changes, and the next state is
\begin{equation}
  \hat{g}_{t+1,k}=\hat{g}_{t,k}+\Delta g_{t+1,k},\qquad \hat{f}_{t+1,k}=\hat{f}_{t,k}+\Delta f_{t+1,k},
  \label{eq:residual}
\end{equation}
where $t=T$ for the first prediction, with $\hat{g}_{T,k}=g_{T,k}$ and $\hat{f}_{T,k}=f_{T,k}$.
The residual parameterization uses the current state as a reference, allowing the predictor to model small per-step changes in geometry and appearance directly.
We zero-initialize the weights and biases of the last layer of both heads, so that at the start of training the prediction copies the last state.

\paragraph{Autoregressive rollout.}
For an $H$-step prediction, we apply the one-step predictor autoregressively on a sliding window of object tokens from the most recent $T$ time steps.
From the second step on, we append the previous prediction of geometry and appearance to the window and remove the tokens of the oldest time step, so that the window covers steps $t-T+1$ to $t$.
The validity mask of every predicted step is copied from the validity mask $V_T$ of the last observed frame $T$.

\subsection{Training objective}
\label{sec:training}

We train the predictor from scratch while all perception components stay frozen.
Each training sample is a window of $T+H$ steps, and we unroll the predictor over the full horizon with backpropagation through time, without detaching the predicted states.
At each rollout step $h$, we compare the updated state $(\hat{g}_{T+h},\hat{f}_{T+h})$ with the target token $(g^\star_{T+h},f^\star_{T+h})$ extracted at step $T+h$ using the fixed perception pipeline, omitting the slot index $k$.
We train the dynamics predictor without target-dataset annotations or an image reconstruction loss.
In practice, we supervise the predicted residuals $\Delta g_{T+h}$ and $\Delta f_{T+h}$ with the target residuals $g^\star_{T+h}-\hat{g}_{T+h-1}$ and $f^\star_{T+h}-\hat{f}_{T+h-1}$; by \cref{eq:residual}, this is equivalent to comparing the updated state with the target token.
The loss at step $h$ is
\begin{equation}
  \mathcal{L}^{(h)}=\lambda_c\mathcal{L}_c+\lambda_s\mathcal{L}_s+\lambda_q\mathcal{L}_q+\lambda_f\mathcal{L}_f,
  \label{eq:step_loss}
\end{equation}
where $\mathcal{L}_c$, $\mathcal{L}_s$, and $\mathcal{L}_q$ are smooth-$\ell_1$ losses~\cite{girshick2015fastrcnn} at step $h$ on the center, log-size, and $q$ components, and $\mathcal{L}_f$ is a mean squared error at step $h$ on the appearance feature.
Each loss term is averaged over slots with $v_{T,k}=v^\star_{T+h,k}=1$, where $v^\star_{T+h,k}$ indicates whether slot $k$ contains a valid target token at step $T+h$; predictions and targets are paired only by this slot index.
The total loss adds the average loss over the remaining steps, weighted by $\lambda_{\text{roll}}$, to the first-step loss:
\begin{equation}
  \mathcal{L}=\mathcal{L}^{(1)}+\frac{\lambda_{\text{roll}}}{H-1}\sum_{h=2}^{H}\mathcal{L}^{(h)}.
  \label{eq:total_loss}
\end{equation}
Loss weights and optimization settings are given in the supplementary material.

\section{Experiments}
\label{sec:experiments}

\paragraph{Datasets.}
We evaluate physical reasoning on the validation splits of CLEVRER~\cite{yi2020clevrer} and ComPhy~\cite{chen2022comphy}.
We evaluate object dynamics prediction on the CLEVRER validation split and on the test tasks of PHYRE-B~\cite{bakhtin2019phyre} under the within-template setting (fold 0).
We evaluate object decomposition and dynamics prediction on the 50 test sequences used in the original GS Physics evaluation~\cite{kim2026gsphysics}, covering the Bowling and Cube Stacks (Cube) scenarios.

\paragraph{Baselines and implementation.}
We compare with the slot-based world models SlotFormer~\cite{wu2023slotformer}, OCVP-Seq~\cite{villarcorrales2023ocvp}, and C-JEPA~\cite{nam2026cjepa} and with the particle-based world model LPWM~\cite{daniel2026lpwm}.
We denote slot-based models with SAVi~\cite{kipf2022savi} and VideoSAUR~\cite{zadaianchuk2023videosaur} slot encoders by (S) and (V), respectively.
\Cref{sec:ablation} also compares \paper with baselines that use the same appearance features.

For \paper, we use frozen SAM~3 and DINOv3 ViT-S/16 on all datasets and train a separate dynamics predictor for each synthetic benchmark and each GS Physics scenario, with a single training seed for each predictor.
The supplementary material gives the prompt, architecture, and optimization settings, the dataset-specific settings, and the baselines used in each evaluation and their training.

\subsection{Physical reasoning}
\label{sec:reasoning}

We train ALOE~\cite{ding2021aloe} for visual question answering (VQA) with the dynamics predictor frozen and include predicted object states only for predictive questions.
On CLEVRER, we roll out object states for 32 future frames after the 128 observed frames, following C-JEPA~\cite{nam2026cjepa}.
For predictive questions, ALOE samples frames from the 0--127 window with observed states only (Obs.) or the 32--159 window with predicted states included (+WM), and we train a separate ALOE model for each setting.
On ComPhy, we roll out object states for 48 future frames after the 127 observed frames, and ALOE uses only the target videos.
For predictive questions, ALOE takes frames from the 6--126 window (Obs.) or the 51--171 window (+WM).
On CLEVRER, each score from our runs averages three evaluations of a single ALOE checkpoint per setting with different frame-sampling seeds; on ComPhy, each score averages three independently trained ALOE models.

\begin{table}[t]
  \centering
  \small
  \setlength{\tabcolsep}{3.5pt}
  \caption{\textbf{Predictive per-question accuracy (\%).}
  Obs.\ uses only observed object states, while +WM includes object states predicted by the world model.
  For the three SAVi-based baselines, Obs.\ is a single score computed from their shared observed slots.}
  \label{tab:vqa_rollout}
  \begin{tabular*}{\linewidth}{@{\extracolsep{\fill}}lcccc@{}}
    \toprule
    & \multicolumn{2}{c}{\textbf{CLEVRER}} & \multicolumn{2}{c}{\textbf{ComPhy}} \\
    \cmidrule(lr){2-3} \cmidrule(lr){4-5}
    \textbf{Model} & Obs. & +WM & Obs. & +WM \\
    \midrule
    SlotFormer (S) & \multirow{3}{*}{72.45} & 70.79 & \multirow{3}{*}{31.6} & 29.9 \\
    OCVP-Seq (S) & & 75.52 & & 31.1 \\
    C-JEPA (S) & & 77.25 & & 32.8 \\
    \cmidrule{1-5}
    C-JEPA (V) & \textbf{85.98} & 86.93 & \textbf{34.9} & 33.3 \\
    \midrule
    \oursrow \textbf{\paper} & 85.73 & \textbf{93.90} & 33.3 & \textbf{38.4} \\
    \bottomrule
  \end{tabular*}
\end{table}

\paragraph{Overall performance.}
\Cref{tab:vqa_clevrer_comphy} compares \paper with existing object-centric world models on CLEVRER and ComPhy.
For CLEVRER, the baseline scores in \cref{tab:vqa_clevrer_comphy} and the baseline +WM scores in \cref{tab:vqa_rollout} are taken from C-JEPA~\cite{nam2026cjepa}.
We compute the Obs.\ scores and all \paper scores ourselves.
On CLEVRER, \paper achieves the highest overall accuracy of 91.54\%, 2.14 percentage points above the strongest baseline, C-JEPA (V), with the largest gain on predictive questions (+6.97 percentage points in per-question accuracy).
On ComPhy, all scores are from our own runs, since the baselines do not report results on this dataset.
\paper also achieves the highest overall accuracy on ComPhy (46.9\%), 2.8 percentage points above C-JEPA (V), with the largest gains over C-JEPA (V) on factual (+5.7) and predictive (+5.1) questions in per-question accuracy.
Further evaluation details are provided in the supplementary material.

\paragraph{Predictive VQA with and without rollouts.}
\Cref{tab:vqa_rollout} compares predictive per-question accuracy in the Obs.\ and +WM settings.
From Obs.\ to +WM, \paper's accuracy rises from 85.73\% to 93.90\% on CLEVRER (+8.17 percentage points) and from 33.3\% to 38.4\% on ComPhy (+5.1 percentage points).
These gains suggest that \paper predicts object states that are informative for reasoning about future events.

\subsection{Object dynamics prediction}
\label{sec:dynamics}

\begin{figure}[t]
  \centering
  \includegraphics[width=\linewidth]{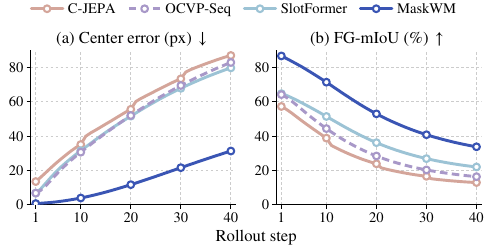}
  \caption{\textbf{Object dynamics prediction on CLEVRER over 40 rollout steps.} (a) Mean object center error (px). (b) FG-mIoU (\%).}
  \label{fig:clevrer_dynamics}
\end{figure}

\paragraph{Trajectory prediction.}
We measure the Euclidean distance between predicted and reference object centers in pixels.
We report per-step mean errors and average displacement error (ADE)~\cite{pellegrini2009you,alahi2016social}.
\paper reads object centers directly from its predicted geometry (\cref{sec:geometry}), and the slot-based baselines compute them from their decoded masks.
For object dynamics prediction on CLEVRER, SlotFormer, OCVP-Seq, and C-JEPA use the same pretrained SAVi encoder.
Given 6 observed frames, we evaluate all models over 40 open-loop prediction steps against reference centers from the released derendering proposals, using objects matched to the reference by all four models.
The shared set covers 89.5\% of objects with valid derendering proposals.
\paper is trained with a 10-step prediction horizon.
\paper achieves the lowest center error at every step (\cref{fig:clevrer_dynamics}(a)) and reduces ADE over 40 steps by about 73\% relative to both SlotFormer and OCVP-Seq.

\begin{figure}[t]
  \centering
  \includegraphics[width=\linewidth]{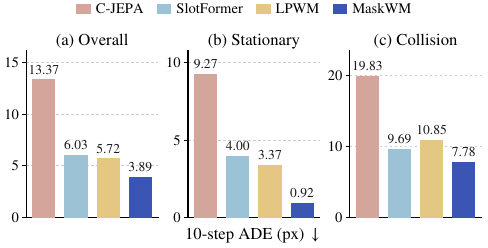}
  \caption{\textbf{Trajectory prediction on the PHYRE test tasks.}
  We report 10-step ADE (px) for (a) all evaluated objects, (b) stationary objects, and (c) objects involved in collisions during rollout.}
  \label{fig:phyre_dynamics}
\end{figure}

\begin{figure}[t]
  \centering
  \includegraphics[width=\linewidth]{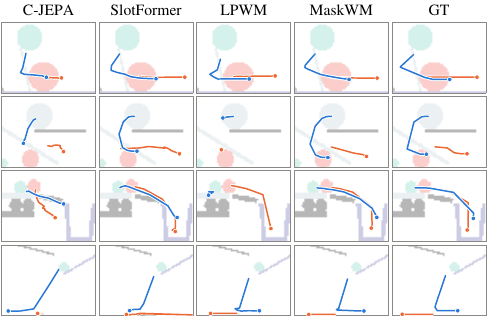}
  \caption{\textbf{Qualitative trajectory prediction on PHYRE.} Each row shows one test example. Predicted and ground-truth (GT) object-center trajectories are overlaid on the last observed frame, and dots mark the final positions.}
  \label{fig:phyre_traj}
  \input{fig/encoders_compare} %
\end{figure}

On PHYRE, all models take 6 observed frames and predict up to 10 steps in open loop without external action inputs.
C-JEPA and SlotFormer use SAVi.
Over the prediction horizon, LPWM uses the mean of its learned latent-action prior, and we use the center of the bounding box enclosing each tracked particle group as its object position.
We match the objects of each model to the ground-truth objects from the simulator states once at the last observed frame by one-to-one Hungarian matching with a distance gate and keep this correspondence over the rollout.
We compute ADE over the valid future steps for objects matched at the last observed frame by all four evaluated models.
\paper achieves an ADE of 3.89\,px, 32.0\% lower than that of LPWM (5.72\,px; \cref{fig:phyre_dynamics}(a)), and the lowest ADE on both stationary objects and objects involved in collisions (\cref{fig:phyre_dynamics}(b,c)).
It also achieves the lowest final displacement error (FDE) of 4.96\,px, compared with 6.88\,px for LPWM.
\Cref{fig:phyre_traj} shows that \paper closely follows the ground-truth trajectories, including changes in motion direction caused by collisions.
In contrast, the baselines often underestimate object displacement or fail to capture these changes.

\paragraph{Foreground mask overlap.}
On CLEVRER, we measure foreground mIoU (FG-mIoU) against the reference foreground masks from the released derendering proposals, using the elliptical masks derived from the predicted geometry of \paper (\cref{sec:geometry}) and the decoded masks of the slot-based baselines.
\paper achieves the highest mean FG-mIoU over steps 1--40 (\cref{fig:clevrer_dynamics}(b)), 55.65\% versus 38.92\% for SlotFormer.
See the supplementary material for evaluation details and additional results.

\subsection{Real-world experiments}
\label{sec:realworld}

\begin{table}[t]
  \centering
  \small
  \setlength{\tabcolsep}{3.5pt}
  \caption{\textbf{Trajectory prediction on GS Physics.} All methods are evaluated on a shared set of objects separated by both fine-tuned VideoSAUR and SAM~3. We report ADE and FDE for moving objects and EPE for stationary objects, all in pixels. The zero- and constant-velocity baselines start from the reference object centers. Bold marks the lowest error among learned models in each column.}
  \label{tab:gs_pred}
  \begin{tabular*}{\linewidth}{@{\extracolsep{\fill}}lcccccc@{}}
    \toprule
    & \multicolumn{3}{c}{\textbf{Bowling}} & \multicolumn{3}{c}{\textbf{Cube}} \\
    \cmidrule(lr){2-4} \cmidrule(lr){5-7}
    \textbf{Model} & ADE & FDE & EPE & ADE & FDE & EPE \\
    \midrule
    \bandrow{refrowcolor} Zero velocity        & 22.3 & 36.4 & 1.0  & 26.6 & 42.6 & 1.9  \\
    \bandrow{refrowcolor} Constant velocity & 19.8 & 38.3 & 3.1  & 34.4 & 66.8 & 8.7  \\
    \midrule
    SlotFormer & 21.6 & 31.5 & 7.9  & 29.8 & 41.4 & 12.4 \\
    OCVP-Seq   & 19.6 & 29.2 & 4.0  & 28.6 & 39.7 & 6.4  \\
    C-JEPA     & 26.5 & 34.2 & 12.8 & 40.8 & 51.0 & 19.5 \\
    \midrule
    \oursrow \textbf{\paper}     & \textbf{12.2} & \textbf{20.7} & \textbf{1.9} & \textbf{22.5} & \textbf{34.5} & \textbf{3.1} \\
    \bottomrule
  \end{tabular*}
\end{table}

\paragraph{Object decomposition on GS Physics.}
We fine-tune SAVi and VideoSAUR on GS Physics from checkpoints pretrained on OBJ3D~\cite{lin2020gswm} and YouTube-VIS~\cite{yang2019youtubevis}, respectively.
As shown in \cref{fig:encoders_compare}, SAVi groups several bowling pins into a single slot, while the ball and the cubes remain in the background.
The fine-tuned VideoSAUR merges adjacent objects into a single slot, making their trajectories difficult to predict separately.
In contrast, SAM~3 separates the adjacent objects into individual masks, from which \paper builds one state per object.
Based on the encoder comparison in the supplementary material, all slot-based baselines use the slots of the fine-tuned VideoSAUR for trajectory prediction.

\paragraph{Trajectory prediction.}
Given 6 observed frames, we evaluate each method's trajectory predictions for the next 10 frames on a shared set of objects separated by both the fine-tuned VideoSAUR encoder and SAM~3.
We report ADE and FDE for moving objects and endpoint error (EPE)~\cite{baker2011epe} between predicted and reference displacements for stationary objects~\cite{chodosh2024reevaluating}.
We also report the zero-velocity~\cite{martinez2017human} and constant-velocity~\cite{scholler2020constant} baselines, which start from the reference object centers at the last observed frame.
As shown in \cref{tab:gs_pred}, among all evaluated methods, including the two reference baselines, \paper achieves the lowest ADE and FDE on moving objects in both scenarios.
Relative to the best slot-based baseline, OCVP-Seq, it reduces ADE by 38\% on Bowling and 21\% on Cube.
On stationary objects, \paper achieves a lower EPE than all slot-based baselines, with 1.9\,px on Bowling and 3.1\,px on Cube.
See the supplementary material for the GS Physics evaluation protocol and additional encoder comparisons, including encoders trained from scratch.

\subsection{Ablation studies and analysis}
\label{sec:ablation}

\begin{table}[t]
  \centering
  \small
  \setlength{\tabcolsep}{2pt}
  \caption{\textbf{CLEVRER VQA with shared appearance features.} We report per-question accuracy (\%). All models share DINOv3 features pooled within the same SAM~3 masks. $|\mathcal{M}|$ is the number of objects selected for masking in the observed context during C-JEPA training.}
  \label{tab:vfm_vqa}
  \begin{tabular*}{\linewidth}{@{\extracolsep{\fill}}lccccc@{}}
    \toprule
    \textbf{Model} & \textbf{Overall} & \textbf{Desc.} & \textbf{Expl.} & \textbf{Pred.} & \textbf{CF} \\
    \midrule
    SlotFormer (VFM) & 86.54 & 91.28 & 86.02 & 85.84 & 59.35 \\
    OCVP-Seq (VFM) & 86.15 & 90.70 & 86.27 & 84.01 & 60.03 \\
    C-JEPA (VFM, $|\mathcal{M}|=0$) & 86.10 & 90.39 & 86.09 & 86.81 & 60.62 \\
    C-JEPA (VFM, $|\mathcal{M}|=4$) & 86.60 & 91.36 & 86.64 & 79.43 & 61.21 \\
    \midrule
    \oursrow \textbf{\paper} & \textbf{91.54} & \textbf{94.31} & \textbf{94.00} & \textbf{93.90} & \textbf{72.11} \\
    \bottomrule
  \end{tabular*}
\end{table}

\paragraph{Comparison with shared appearance features.}
Unless otherwise noted, we conduct the analyses in this section on CLEVRER.
We provide SlotFormer, OCVP-Seq, and C-JEPA with the same vision foundation model (VFM) appearance features as \paper, \ie, DINOv3 features pooled within the same SAM~3 masks, and denote these variants by (VFM).
As shown in \cref{tab:vfm_vqa}, \paper achieves 91.54\% overall accuracy, 4.94 percentage points above the best of these baselines, C-JEPA (VFM, $|\mathcal{M}|=4$).
The four VFM baselines lie within 0.5 percentage points of each other overall, whereas \paper leads on every question type.
Thus, even with shared appearance features, how object states are represented and predicted matters for reasoning.

\begin{table}[t]
  \centering
  \small
  \setlength{\tabcolsep}{2pt}
  \caption{\textbf{Geometry representation ablation on CLEVRER.} We report ADE in pixels over 10- and 40-step rollouts. Dim.\ denotes the number of geometry input dimensions. Shape encodes orientation and elongation from second-order mask moments.}
  \label{tab:geometry}
  \begin{tabular*}{\linewidth}{@{\extracolsep{\fill}}lccc@{}}
    \toprule
    \textbf{Geometry input} & \textbf{Dim.} & \textbf{ADE@10} & \textbf{ADE@40} \\
    \midrule
    None & 0 & 5.071 & 20.99 \\
    Center & 2 & 1.710 & 14.10 \\
    Center + size & 3 & 1.635 & 13.88 \\
    \midrule
    \oursrow \textbf{Center + size + shape (full)} & 5 & \textbf{1.556} & \textbf{13.45} \\
    \bottomrule
  \end{tabular*}
\end{table}

\paragraph{Geometric representation.}
As shown in \cref{tab:geometry}, the full geometry representation achieves the lowest ADE at both horizons.
Compared with predicting geometry from appearance alone (None in \cref{tab:geometry}), it reduces ADE@10 by 69.3\% and ADE@40 by 35.9\%.
Explicitly representing object centers yields the largest reduction in trajectory error, while adding size and shape provides further improvements at both horizons.

\paragraph{Roles of geometry and appearance.}
The geometry-only variant uses the mask-derived center, size, and shape as its object state, and the appearance-only variant uses mask-pooled DINOv3 features.
The geometry-only variant achieves an overall VQA accuracy of 47.93\%, compared with 91.54\% for the full model, which indicates that appearance is important for VQA.
Adding geometry to appearance further improves predictive and counterfactual accuracy, indicating that spatial information complements appearance.
Since counterfactual questions use only observed states, this gain suggests that geometry is useful even without rollouts.
The supplementary material reports the full geometry and input-component ablations.

\begin{figure}[t]
  \centering
  \includegraphics[width=\linewidth]{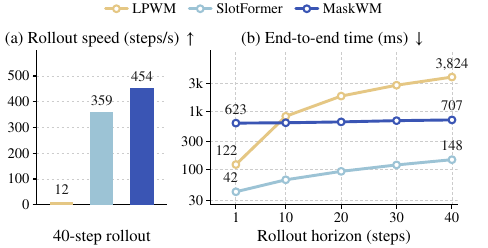}
  \caption{\textbf{Rollout speed and end-to-end inference time on PHYRE.} We measure timings on a single NVIDIA RTX A5000 GPU with a batch size of 1. (a) Predictor throughput for a 40-step rollout, excluding perception and readout. (b) End-to-end time from the observed RGB frames to the predicted object positions, with a logarithmic vertical axis.}
  \label{fig:latency}
\end{figure}

\paragraph{Inference time.}
On PHYRE, \paper obtains SAM~3 masks once over the observed frames and then rolls out object tokens, reading object positions directly from the predicted geometry.
Its predictor achieves the highest throughput among the three models for a 40-step rollout, 454 steps/s (\cref{fig:latency}(a)).
The initial perception cost, mainly from SAM~3, is incurred only once and accounts for most of the end-to-end time.
Extending the rollout from 1 to 40 steps increases the end-to-end time by only about 84\,ms (\cref{fig:latency}(b)).
\paper is faster than LPWM from 10 to 40 steps.

\section{Conclusion}
\label{sec:conclusion}

We presented \paper, an object-centric world model that represents each tracked
object with geometry computed from mask moments and appearance features pooled
within the same mask.
Its dynamics predictor forecasts per-step changes in geometry and appearance
and is trained without an image reconstruction loss.
\paper outperforms the evaluated object-centric baselines in object dynamics
prediction on synthetic and real-world videos.
It also achieves the highest overall and predictive VQA accuracy among the
evaluated object-centric world models on physical reasoning benchmarks.
Explicit geometry allows object dynamics to be read directly from
predicted states, and our ablations show that it substantially reduces
trajectory error and complements appearance in physical reasoning.

{
    \small
    \bibliographystyle{ieeenat_fullname_keepcase} %
    \bibliography{main,suppl}
}

\clearpage
\appendix
\edef\arxivappendixpage{\the\value{page}}
\let\arxivmaketitlesupplementary\maketitlesupplementary
\renewcommand{\maketitlesupplementary}{\setcounter{page}{\arxivappendixpage}\arxivmaketitlesupplementary}
\clearpage
\setcounter{page}{1}
\maketitlesupplementary

\setcounter{section}{0}
\renewcommand{\thesection}{\Alph{section}}
\renewcommand{\theHsection}{supp.\Alph{section}}
\setcounter{table}{0}
\renewcommand{\thetable}{S\arabic{table}}
\renewcommand{\theHtable}{supp.\arabic{table}}
\setcounter{figure}{0}
\renewcommand{\thefigure}{S\arabic{figure}}
\renewcommand{\theHfigure}{supp.\arabic{figure}}
\setcounter{equation}{0}
\renewcommand{\theequation}{S\arabic{equation}}
\renewcommand{\theHequation}{supp.\arabic{equation}}

\begingroup
\setlength{\parskip}{0pt}
\hypersetup{linkcolor=black}
\renewcommand{\texorpdfstring}[2]{}
\newcommand{\supptocsection}[1]{\par\vspace{4pt}\noindent\hyperref[#1]{\textbf{\makebox[1.3em][l]{\ref*{#1}.}\nameref*{#1}}}\hfill\makebox[1.4em][r]{\textbf{\pageref*{#1}}}\par}
\newcommand{\supptocsubsection}[1]{\noindent\hspace{1.7em}\hyperref[#1]{\makebox[2.1em][l]{\ref*{#1}.}\nameref*{#1}}\nobreak\hspace{0.3em}\dotfill\nobreak\makebox[1.4em][r]{\pageref*{#1}}\par}
\section*{Contents}
\supptocsection{sec:supp_impl}
\supptocsubsection{sec:supp_segmentation}
\supptocsubsection{sec:supp_predictor}
\supptocsubsection{sec:supp_aloe}
\supptocsection{sec:supp_eval}
\supptocsubsection{sec:supp_datasets}
\supptocsubsection{sec:supp_baselines}
\supptocsubsection{sec:supp_vqa_eval}
\supptocsection{sec:supp_reasoning}
\supptocsubsection{sec:supp_clevrer_traj}
\supptocsubsection{sec:supp_phyre_traj}
\supptocsubsection{sec:supp_comphy_vqa}
\supptocsection{sec:supp_realworld}
\supptocsubsection{sec:supp_encoders}
\supptocsubsection{sec:supp_gs_traj}
\supptocsection{sec:supp_ablation}
\supptocsubsection{sec:supp_geometry_ablation}
\supptocsubsection{sec:supp_vfm}
\supptocsubsection{sec:supp_perception_sensitivity}
\supptocsection{sec:supp_efficiency}
\supptocsection{sec:supp_qualitative}
\par\vspace{6pt}
\endgroup

\section{Implementation details}
\label{sec:supp_impl}

\subsection{Perception}
\label{sec:supp_segmentation}

\paragraph{Segmentation.}
We use the released SAM~3~\cite{carion2026sam3} checkpoint in image mode with the settings of \cref{tab:perception_config} and the same generic text prompt, ``distinct object'', on all datasets, so we do not name dataset-specific object categories.
The only dataset-specific setting is the confidence threshold of \cref{sec:perception}.
With the default of 0.5, SAM~3 misses many cubes on GS Physics, so we lower it to 0.25 on Cube.
We verified this value by cube detection on the held-out training sequences, not by trajectory errors.

\begin{table}[t]
  \centering
  \small
  \setlength{\tabcolsep}{3pt}
  \caption{Perception settings.}
  \label{tab:perception_config}
  \vspace{2pt}%
  \begin{tabular*}{\linewidth}{@{\extracolsep{\fill}}ll@{}}
    \toprule
    \textbf{Setting} & \textbf{Value} \\
    \midrule
    \multicolumn{2}{@{}l}{\textit{Segmentation}} \\
    Text prompt & ``distinct object'' \\
    Confidence threshold & 0.5 (0.25 on Cube) \\
    Mask NMS IoU threshold & 0.3 \\
    Small-component removal & $<$2\% of the largest or $<$3 pixels \\
    \midrule
    \multicolumn{2}{@{}l}{\textit{Tracking}} \\
    Cost weights & $w_d=w_p=0.5$ \\
    Distance cap & $d_{\mathrm{cap}}=3$ \\
    Eligibility gates & $g_{\mathrm{IoU}}=0.1$, $g_d=2$, $\tau=0.4$ \\
    Track termination & 3 consecutive unmatched frames \\
    \midrule
    \multicolumn{2}{@{}l}{\textit{Appearance}} \\
    Backbone & DINOv3 ViT-S/16 \\
    Feature dimension & 384 before PCA, $D_f=128$ after \\
    \bottomrule
  \end{tabular*}
  \par\vspace{6pt}
\end{table}

\paragraph{Causal tracking.}
\label{sec:supp_tracking}
For a track whose last matched detection is $i$ and a current detection $j$, the two costs of \cref{eq:assoc_cost} are
\begin{equation}
\begin{aligned}
  a &= 1-\mathrm{IoU}+w_d\min(d,\,d_{\mathrm{cap}}),\\
  b &= 1-\cos(\tilde{f}_i,\tilde{f}_j)+\lvert s_j-s_i\rvert+w_p\Delta/D,
\end{aligned}
\label{eq:track_cost}
\end{equation}
where IoU is that of the two masks, $\Delta$ is the distance between the object centers, $D$ is the image diagonal, and $\tilde{f}$ is the mask-pooled DINOv3 feature before PCA (\cref{eq:appearance}).
With the mask area $A$ in pixels, $d=\Delta/\sqrt{A_i}$ and $s=\log\sqrt{A}$ (not standardized, unlike in the tokens).
A pair is eligible if $\mathrm{IoU}\ge g_{\mathrm{IoU}}$, $d\le g_d$, or $b\le\tau$, and only eligible pairs enter the Hungarian assignment~\cite{kuhn1955hungarian} with the cost $\mathcal{C}$ of \cref{eq:assoc_cost}.
Unmatched detections start new tracks.
A track ends at the third consecutive frame without a match.
An object that reappears afterward starts a new track in a new slot, without re-identification.
A slot is valid at a frame only if its track has a matched mask at that frame, so an object whose track is unmatched at the last observed frame is not rolled out.

\par\kern1pt%
\paragraph{Geometry and appearance.}
\label{sec:supp_features}
In each token, we divide both center coordinates by the frame width and standardize $\log\sqrt{A}$ with its training-split mean and standard deviation (\cref{tab:dataset_config}); ComPhy uses those of CLEVRER.
We use $q$ as is (\cref{sec:geometry}).
In \cref{eq:appearance}, the coverage $\rho_j$ is the fraction of the $16\times16$ image region of DINOv3~\cite{simeoni2026dinov3} patch $j$ that belongs to the mask.
We fit one 128-dimensional PCA projection on DINOv3 patch features randomly sampled from the MOVi-A~\cite{greff2022kubric} training videos and use it unchanged on all benchmarks, so they share one appearance feature space.
We apply it to the mask-pooled feature $\tilde{f}$ and divide its output by a fixed scalar without per-dimension whitening.

\par\kern1pt%
\paragraph{Elliptical approximation.}
To compute FG-mIoU, we convert each object's predicted geometry into an ellipse with the same centroid, area, and orientation (\cref{sec:geometry}), without a learned decoder.
With the area $A$ recovered from the predicted log size and the elongation \mbox{$\alpha=\min(\lVert q\rVert_2,\,1-10^{-3})$}, the ellipse has the semi-axes
\predisplaypenalty=0 %
\begin{equation}
  r_1=\sqrt{\frac{A\kappa}{\pi}},\qquad r_2=\sqrt{\frac{A}{\pi\kappa}},\qquad \kappa=\sqrt{\frac{1+\alpha}{1-\alpha}},
\end{equation}
\predisplaypenalty=10000
and its major axis has the angle $\theta=\frac{1}{2}\operatorname{atan2}(q_y,q_x)$.

\subsection{Dynamics predictor and training}
\label{sec:supp_predictor}

\Cref{tab:predictor_config} lists the predictor settings shared by all datasets, and \cref{tab:dataset_config} those that differ.
We set $\lambda_f$ per dataset without using the evaluation splits.
In \cref{eq:step_loss}, $\mathcal{L}_c$ averages the smooth-$\ell_1$ losses~\cite{girshick2015fastrcnn} of the two center components, $\mathcal{L}_q$ sums those of the two components of $q$, and $\mathcal{L}_f$ averages the squared errors over the appearance dimensions.
On ComPhy and GS Physics, tracks fill the $K$ slots of a prediction window in the order of their first appearance, so the inputs of a rollout never depend on future frames.
On CLEVRER and in the ComPhy training windows and ALOE inputs, the $K$ slots hold every track.
Some PHYRE test rollouts have more than $K$ tracks, and we keep the 12 tracks that are visible in the largest number of observed frames; 0.43\% of the reference objects are left without a slot.

\subsection{Physical reasoning model}
\label{sec:supp_aloe}

Like C-JEPA~\cite{nam2026cjepa}, we use the ALOE~\cite{ding2021aloe} implementation released with SlotFormer~\cite{wu2023slotformer} and the settings that C-JEPA reports for CLEVRER (\cref{tab:aloe_config}).
Only the input dimension, the number of slots, and the shorter training on ComPhy differ.
ALOE is trained with the dynamics predictor frozen and takes the 133-dimensional object tokens of \paper for all $K$ slots; empty slots are zero vectors.
For +WM, we predict frames with two stride-2 rollouts, one on even and one on odd frames.
Each has 16 steps on CLEVRER and 24 on ComPhy (32 and 48 frames), beyond the training horizon $H=10$.
The baselines on ComPhy use the same rollout procedure.
On CLEVRER, we train one ALOE model for each setting, Obs.\ or +WM, and use its final checkpoint.
On ComPhy, we train three ALOE models with different seeds for each predictor and setting and select each checkpoint by the accuracy on the held-out training videos.

\begin{table}[t]
  \centering
  \small
  \setlength{\tabcolsep}{3pt}
  \caption{Settings of the dynamics predictor, shared by all datasets, and of ALOE.}
  \label{tab:predictor_config}
  \label{tab:aloe_config}
  \begin{tabular*}{\linewidth}{@{\extracolsep{\fill}}ll@{}}
    \toprule
    \textbf{Setting} & \textbf{Value} \\
    \midrule
    \multicolumn{2}{@{}l}{\textit{Predictor architecture}} \\
    Token embedding & MLP, $133\to256\to256$ \\
    Positional encoding & Sinusoidal~\cite{vaswani2017attention}, temporal only \\
    Transformer & 4 layers, 8 heads \\
    Width, FFN dimension & 256, 512 \\
    Attention mask & Block-causal, invalid slots masked \\
    Output heads & Two-layer MLPs, 5 and 128 outputs \\
    Head initialization & Zero last layer \\
    \midrule
    \multicolumn{2}{@{}l}{\textit{Predictor optimization}} \\
    Optimizer & AdamW~\cite{loshchilov2019adamw} \\
    Learning rate & $2\times10^{-4}$ \\
    Weight decay & $10^{-4}$ \\
    Warmup & 1,000 steps \\
    Schedule & Cosine decay to 0.5\% of the peak \\
    Gradient clipping & 1.0 \\
    Batch size & 256 \\
    \midrule
    \multicolumn{2}{@{}l}{\textit{Predictor loss weights}} \\
    $\lambda_c$ & 2400 \\
    $\lambda_s$, $\lambda_{\text{roll}}$ & 1 \\
    $\lambda_q$ & 3.2 \\
    \midrule
    \multicolumn{2}{@{}l}{\textit{ALOE (VQA)}} \\
    Transformer & 12 layers, 8 heads \\
    Width, FFN dimension & 144, 512 \\
    Embedding, classifier MLP & 16, 128 \\
    Positional encoding & Learnable \\
    Optimizer & Adam~\cite{kingma2015adam}, learning rate $10^{-3}$ \\
    Schedule & 10\% warmup, cosine decay \\
    Batch size & 96 \\
    Epochs & 400 (CLEVRER), 100 (ComPhy) \\
    \bottomrule
  \end{tabular*}
\end{table}

\begin{table*}[t]
  \centering
  \small
  \setlength{\tabcolsep}{2.5pt}
  \caption{Datasets and dataset-specific settings of \paper. All datasets use $T=6$ observed and $H=10$ predicted steps in training. For GS Physics, the sequence counts are totals over Bowling and Cube.}
  \label{tab:dataset_config}
  \label{tab:datasets}
  \begin{tabular}{@{}lcccc@{}}
    \toprule
    \textbf{Setting} & \textbf{CLEVRER} & \textbf{ComPhy} & \textbf{PHYRE} & \textbf{GS Physics} \\
    \midrule
    Training & 10,000 videos & 7,200 videos & 1,600 tasks (315,925 rollouts) & 407 sequences \\
    Model selection & -- & 800 videos & 400 development tasks & 45 sequences \\
    Evaluation split & 5,000 validation videos & 2,000 validation videos & 500 test tasks & 50 test sequences \\
    Frames, resolution & 128, $480\times320$ & 127, $480\times320$ & 16 at 1 FPS, $256\times256$ & 60 (Bowling), 45 (Cube), $640\times480$ \\
    \midrule
    Stride (frames) & 2 & 2 & 1 & 1 \\
    Slots $K$ & 12 & 8 & 12 & 24 \\
    $\log\sqrt{A}$ mean, std. & 3.661, 0.306 & 3.661, 0.306 & 2.866, 0.505 & 3.365, 0.630 \\
    $\lambda_f$ & 1 & 1 & 0.5 & 1 \\
    Training steps & 113,670 & 72,540 & 37,020 & Up to 72,540 per scenario \\
    \bottomrule
  \end{tabular}
\end{table*}

\section{Experimental setup}
\label{sec:supp_eval}

\subsection{Datasets and model selection}
\label{sec:supp_datasets}

\Cref{tab:datasets} summarizes the datasets.
On PHYRE~\cite{bakhtin2019phyre}, we use the within-template setting of PHYRE-B (fold 0).
On ComPhy~\cite{chen2022comphy}, we evaluate on the official validation videos, since the answers of the official test split are not public, and hold out a random 10\% of the training videos for model selection.
On GS Physics, we exclude the 27 training sequences that the official code~\cite{kim2026gsphysics} skips, use the official test split, and hold out 10\% of the remaining training sequences of each scenario for model selection.

\paragraph{Checkpoint selection.}
On CLEVRER, we use the final checkpoints of the predictors that we train.
On PHYRE, we select each predictor on the development tasks by its own future prediction loss (the future slot error for SlotFormer and C-JEPA and the ELBO for LPWM~\cite{daniel2026lpwm}).
On ComPhy and GS Physics, we select all predictors, including that of \paper, by the same center error on the held-out training data.
The reference centers are used only for this selection, not for training.
On ComPhy, this error is measured on the predicted frames that ALOE uses, with reference centers projected from the 3D object positions of the annotations.
On ComPhy only, we train every predictor with three seeds and keep the seed with the lowest error, without using VQA accuracy.
On GS Physics, we compute this error after removing the mean offset between each model's centers and the reference centers over the observed frames.
There, we stop training when it has not decreased for a quarter of the maximum number of steps.
For SlotFormer and OCVP-Seq, the stopping rule monitors their slot loss on the held-out data instead, which gives the same checkpoints as the center error.
Selecting the checkpoint of \paper by its own held-out loss instead raises its moving ADE on Bowling from 12.17 to 13.52\,px and leaves Cube unchanged, so \paper keeps the lowest errors among the learned models in \cref{tab:gs_pred}.

\subsection{Baselines}
\label{sec:supp_baselines}

\Cref{tab:baselines} lists the baselines in each evaluation, and \cref{tab:clevrer_baseline_config} lists the settings of the baseline predictors that we train on CLEVRER and ComPhy.

\paragraph{CLEVRER.}
The CLEVRER baseline results in \cref{tab:vqa_clevrer_comphy} and the CLEVRER +WM baseline results in \cref{tab:vqa_rollout} are those reported by C-JEPA~\cite{nam2026cjepa}, which uses the same ALOE setup as ours (\cref{sec:supp_aloe}).
All other VQA results, including every Obs.\ result and all ComPhy results, are from our runs.
SlotFormer, OCVP-Seq, and C-JEPA (S) share one Obs.\ result, since C-JEPA states that they use the same SAVi~\cite{kipf2022savi} encoder.
Following its official implementation, SlotFormer discards the training windows in which an object enters the camera view after the fourth observed frame, keeping 73.6\% of them.

\paragraph{PHYRE.}
SlotFormer and C-JEPA use the frozen SAVi checkpoint that the authors of SlotFormer released for fold 0 of PHYRE, trained on its training and development tasks.
The released SlotFormer predictor observes a single frame, so we train the predictors of SlotFormer and C-JEPA with 6 observed and 10 predicted frames, and the full LPWM on whole 16-frame clips as in its official objective.
All are trained from scratch with their official code on the same training rollouts as \paper.

\paragraph{ComPhy.}
We train SAVi and VideoSAUR~\cite{zadaianchuk2023videosaur} (7 slots of 128 dimensions) with their official recipes on the training videos and train the predictors of all baselines on them.

\paragraph{GS Physics.}
Following DIAS~\cite{zhao2025dias}, which trains SlotFormer on VideoSAUR slots, we train the predictors of SlotFormer, OCVP-Seq, and C-JEPA on the slots of the fine-tuned VideoSAUR (\cref{sec:supp_encoders}) separately for each scenario, each with a single seed.
For C-JEPA, we mask 8 of the 24 slots and otherwise follow its official recipe.
SlotFormer and OCVP-Seq use only their slot losses, since VideoSAUR decodes features rather than images.

\begin{table*}[t]
  \centering
  \small
  \caption{Baselines in each evaluation, with their object encoders and dynamics predictors.}
  \label{tab:baselines}
  \def\RR{\raggedright}%
  \begin{tabular}{@{}p{0.17\textwidth}p{0.27\textwidth}p{0.25\textwidth}p{0.23\textwidth}@{}}
    \toprule
    \RR \textbf{Evaluation} & \RR \textbf{Models} & \RR \textbf{Object encoder} & \RR \textbf{Predictor or result source} \tabularnewline
    \midrule
    \RR CLEVRER VQA & \RR SlotFormer, OCVP-Seq, C-JEPA (S) & \RR SAVi released by C-JEPA (Obs.) & \RR Reported by C-JEPA (+WM) \tabularnewline
    \addlinespace[4pt]
      & \RR C-JEPA (V) & \RR VideoSAUR released by C-JEPA (Obs.) & \RR Reported by C-JEPA (+WM) \tabularnewline
    \addlinespace[4pt]
      & \RR SlotFormer, OCVP-Seq, C-JEPA (VFM) & \RR SAM~3 masks and DINOv3 features of \paper & \RR Trained by us \tabularnewline
    \cmidrule{1-4}
    \RR CLEVRER dynamics & \RR SlotFormer (S), OCVP-Seq (S), C-JEPA (S) & \RR SAVi released by C-JEPA & \RR Trained by us (C-JEPA: released) \tabularnewline
    \cmidrule{1-4}
    \RR ComPhy VQA & \RR SlotFormer, OCVP-Seq, C-JEPA (S), C-JEPA (V) & \RR SAVi and VideoSAUR, trained by us & \RR Trained by us \tabularnewline
    \cmidrule{1-4}
    \RR PHYRE dynamics & \RR SlotFormer, C-JEPA & \RR SAVi released by SlotFormer & \RR Trained by us \tabularnewline
    \addlinespace[4pt]
      & \RR LPWM & \RR LPWM encoder, trained by us & \RR Trained by us \tabularnewline
    \cmidrule{1-4}
    \RR GS Physics dynamics & \RR SlotFormer, OCVP-Seq, C-JEPA & \RR VideoSAUR fine-tuned on GS Physics & \RR Trained by us \tabularnewline
    \bottomrule
  \end{tabular}
\end{table*}

\begin{table*}[t]
  \centering
  \small
  \caption{Settings of the baseline predictors that we train on CLEVRER and ComPhy, all with 6 observed and 10 predicted steps at a stride of 2 frames for 30 epochs. (S) models take seven 128-dimensional SAVi slots, and (VFM) models take the appearance features of \paper (\cref{sec:supp_vfm}). C-JEPA masks 2 of the 7 SAVi slots, 4 of the 7 VideoSAUR slots, or 0 or 4 of the 12 VFM slots.}
  \label{tab:clevrer_baseline_config}
  \label{tab:comphy_baseline_config}
  \begin{tabular}{@{}lccc@{}}
    \toprule
    \textbf{Setting} & \textbf{SlotFormer} & \textbf{OCVP-Seq} & \textbf{C-JEPA} \\
    \midrule
    Transformer & 4 layers, 8 heads & 2 layers, 4 heads & 6 layers, 16 heads \\
    Width, FFN dimension & 256, 1,024 & 128, 256 & 128, 2,048 \\
    Learning rate & $2\times10^{-4}$ & $10^{-4}$ & $5\times10^{-4}$ \\
    Schedule & 5\% warmup, cosine & 5-epoch warmup, decay to $10^{-6}$ & Constant \\
    \bottomrule
  \end{tabular}
\end{table*}

\subsection{Evaluation protocols}
\label{sec:supp_vqa_eval}
\label{sec:supp_stats}

\paragraph{Confidence intervals.}
All confidence intervals are 95\% percentile bootstrap intervals.
We resample videos on CLEVRER and ComPhy, tasks on PHYRE, and sequences on GS Physics, and use the same resamples for both sides of each paired difference.
On ComPhy, each resample pools the answers of the ALOE models used for each score.
The intervals are conditional on the trained models and thus exclude the variation across training seeds and ALOE models.

\paragraph{Object matching.}
In all trajectory evaluations, we match the objects of each model one-to-one to the reference objects once at the last observed frame by Hungarian matching and keep the pairs over the rollout.
Only the matching criterion differs between datasets.
Each comparison uses the shared set of objects that all compared models match, and the slot-based models read out each center as the centroid of the decoded mask of the matched slot (decoder readout).

\paragraph{VQA.}
On CLEVRER, ALOE samples 25 frames at a stride of 5 from a random start within the window of each setting (\cref{sec:reasoning}).
We compute accuracy on the 76,368 validation questions with the released evaluation script, where a multiple-choice question is correct only if all its options are answered correctly.
On ComPhy, ALOE takes 25 fixed frames at a stride of 5, frames 6--126, except for predictive questions in the +WM setting, which use 16 observed and 9 predicted frames.
We evaluate each of the three ALOE models once on the 13,866 validation questions.

\begin{figure*}[t]
  \centering
  \begingroup
  \small
  \captionof{table}{Trajectory prediction errors (px) on the shared set of CLEVRER, with two readouts for the slot-based models and the ADE of the objects involved in collisions (Coll.). The 10-step and 40-step results use different sets of trajectories (\cref{sec:supp_dyn_eval}). The 95\% confidence intervals of ADE and Coll.\ ADE are within $\pm$0.25\,px at 10 steps and $\pm$0.55\,px at 40 steps for every row.}
  \label{tab:clevrer_traj_ci}
  \label{tab:clevrer_traj_horizon}
  \label{tab:clevrer_traj_readout}
  \begin{tabular}{@{}llcccccccc@{}}
    \toprule
    & & \multicolumn{4}{c}{\textbf{10 steps}} & \multicolumn{4}{c}{\textbf{40 steps}} \\
    \cmidrule(lr){3-6} \cmidrule(lr){7-10}
    \textbf{Model} & \textbf{Readout} & ADE $\downarrow$ & FDE $\downarrow$ & disp-ADE $\downarrow$ & Coll.\ ADE $\downarrow$ & ADE $\downarrow$ & FDE $\downarrow$ & disp-ADE $\downarrow$ & Coll.\ ADE $\downarrow$ \\
    \midrule
    \multirow{2}{*}{SlotFormer (S)} & Decoder & 18.03 & 28.70 & 15.64 & 21.28 & 49.40 & 79.73 & 48.42 & 56.11 \\
     & MLP probe & 13.78 & 22.45 & 13.04 & 17.27 & 42.15 & 70.81 & 42.11 & 48.54 \\
    \addlinespace[3pt]
    \multirow{2}{*}{OCVP-Seq (S)} & Decoder & 16.73 & 27.52 & 14.17 & 19.44 & 49.88 & 82.88 & 48.92 & 55.97 \\
     & MLP probe & 15.55 & 25.80 & 14.46 & 18.54 & 47.31 & 79.53 & 47.09 & 52.68 \\
    \addlinespace[3pt]
    \multirow{2}{*}{C-JEPA (S)} & Decoder & 22.96 & 32.74 & 21.12 & 24.98 & 55.37 & 86.95 & 54.68 & 60.65 \\
     & MLP probe & 18.84 & 28.00 & 18.30 & 21.89 & 50.85 & 82.22 & 50.80 & 56.62 \\
    \midrule
    \oursrow \textbf{\paper} & Direct & \textbf{1.52} & \textbf{2.75} & \textbf{1.37} & \textbf{3.32} & \textbf{13.41} & \textbf{31.30} & \textbf{13.31} & \textbf{19.34} \\
    \bottomrule
  \end{tabular}
  \endgroup
  \par\vspace{10pt}%
  \includegraphics[width=0.88\textwidth]{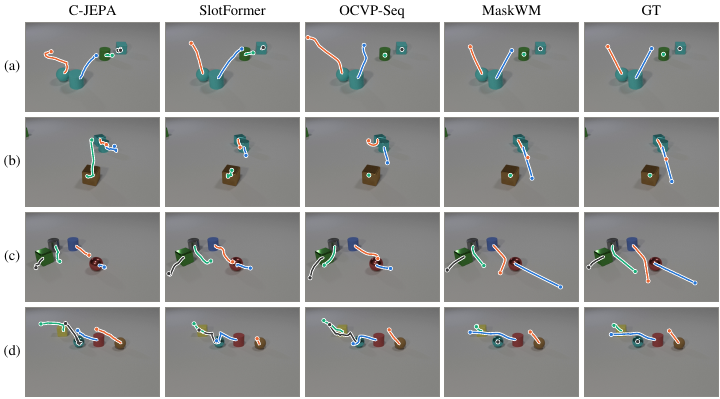}
  \par\vspace{6pt}
  \caption{Qualitative trajectory prediction on CLEVRER. Each row shows one validation example, with collisions during the predicted steps in (c, d) but not in (a, b). Predicted and reference (GT) object-center trajectories over the 40 predicted steps are overlaid on the last observed frame, and dots mark the final positions.}
  \label{fig:clevrer_traj_supp}
\end{figure*}

\begin{figure*}[t]
  \centering
  \begingroup
  \small
  \captionof{table}{Trajectory prediction errors (px) on the shared set of the PHYRE test tasks for all, moving (Mov.), stationary (Stat.), and collision (Coll.) objects, and the percentage of ground-truth objects that each model and readout matches at the last observed frame. The lower block reads out the baselines with MLP probes and uses the objects of the shared set that the SAVi probe also matches. Bold marks the lowest error in each block.}
  \label{tab:phyre_traj_ci}
  \label{tab:phyre_traj_motion}
  \label{tab:phyre_traj_diff}
  \begin{tabular}{@{}llccccccc@{}}
    \toprule
    \textbf{Model} & \textbf{Readout} & ADE $\downarrow$ & FDE $\downarrow$ & Mov.\ ADE $\downarrow$ & Mov.\ disp-ADE $\downarrow$ & Stat.\ ADE $\downarrow$ & Coll.\ ADE $\downarrow$ & Matched (\%) \\
    \midrule
    SlotFormer & Decoder & 6.03 & 7.17 & 9.07 & 8.32 & 4.00 & 9.69 & 89.9 \\
    C-JEPA & Decoder & 13.37 & 14.71 & 19.39 & 18.65 & 9.27 & 19.83 & 89.9 \\
    LPWM & Box & 5.72 & 6.88 & 9.12 & 8.34 & 3.37 & 10.85 & 95.0 \\
    \oursrow \textbf{\paper} & Direct & \textbf{3.89} & \textbf{4.96} & \textbf{8.18} & \textbf{8.16} & \textbf{0.92} & \textbf{7.78} & 99.3 \\
    \midrule
    SlotFormer & MLP probe & 5.16 & 6.30 & 8.19 & \textbf{7.93} & 3.13 & 8.65 & 90.9 \\
    C-JEPA & MLP probe & 12.45 & 13.86 & 18.49 & 18.29 & 8.26 & 18.90 & 90.9 \\
    LPWM & MLP probe & 4.71 & 5.92 & 8.36 & 8.12 & 2.18 & 9.98 & 95.0 \\
    \oursrow \textbf{\paper} & Direct & \textbf{3.83} & \textbf{4.91} & \textbf{8.08} & 8.06 & \textbf{0.88} & \textbf{7.71} & 99.3 \\
    \bottomrule
  \end{tabular}
  \endgroup
  \par\vspace{8pt}%
  \includegraphics[width=0.85\textwidth]{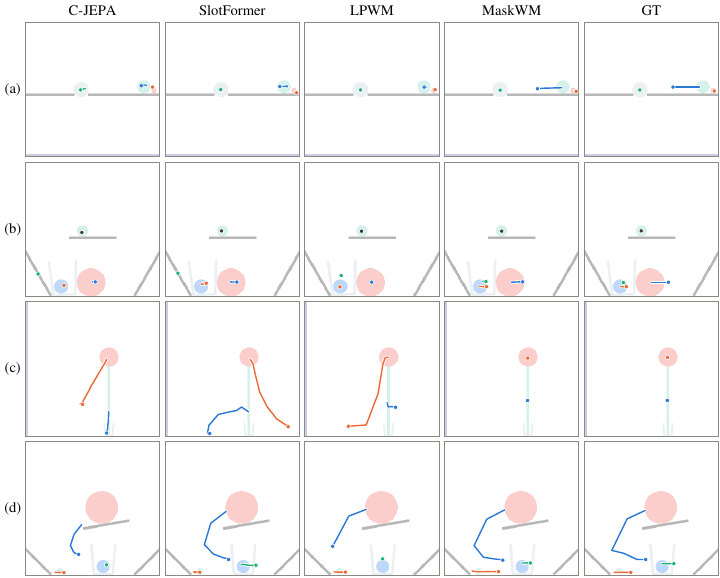}
  \par\vspace{2pt}
  \caption{Qualitative trajectory prediction on PHYRE. Each row shows one test example. Predicted and ground-truth (GT) object-center trajectories over the 10 predicted steps are overlaid on the last observed frame, and dots mark the final positions.}
  \label{fig:phyre_traj_supp}
\end{figure*}

\paragraph{Object dynamics on CLEVRER.}
\label{sec:supp_dyn_eval}
The reference trajectories come from the derendered object proposals released with the dataset~\cite{yi2020clevrer}, which are produced by a learned detector and thus serve as pseudo ground truth.
We evaluate all 10-step and 40-step rollouts of the validation videos with complete proposals.
The matching criterion is the fraction of each reference mask covered by the mask of the model (the SAM~3 mask for \paper).
We keep pairs with a fraction of at least 0.5 and treat model masks that cover more than 20\% of the frame as background.
The shared set covers 89.0\% (10 steps) and 89.5\% (40 steps) of the objects with valid proposals, and almost all excluded objects are missed by the SAVi-based models.
An object is involved in a collision in a rollout if the collision annotations of CLEVRER list a collision of this object within the predicted frames.
For the slot-based models, we also read out centers with an MLP probe trained to map the SAVi slots of training videos to their reference centers; the objects are still matched by their decoded masks.
The displacement ADE (disp-ADE) averages $\lVert(\hat{p}_h-\hat{p}_0)-(p_h-p_0)\rVert_2$ over the valid future steps, where $\hat{p}_h$ and $p_h$ are the predicted and reference centers at step $h$ and $h=0$ is the last observed frame.
FG-mIoU follows the Hungarian mIoU of the evaluation code released with SlotFormer~\cite{wu2023slotformer} at $64\times64$ resolution on all 40-step rollouts.

\paragraph{Object dynamics on PHYRE.}
We evaluate on the 500 test tasks of PHYRE-B with up to 10 solving and 40 non-solving actions per task, sampled as in SlotFormer~\cite{wu2023slotformer}.
Frames padded after a task is solved are excluded, and FDE is measured at the last valid frame.
The reference objects are the simulator positions of the dynamic bodies and the action ball, and the matching criterion is the center distance with a gate that scales with the object diameter.
The shared set covers 87.4\% of the objects with a valid future frame.
Since the particles of LPWM are tied to patches rather than to objects, its box readout groups overlapping particles of similar color, takes the center of the box enclosing each group, and links the groups over time.
These rules are set on training rollouts before any evaluation, and the readout has no fitted parameters.
The MLP probes, trained on training tasks, map the SAVi slots of SlotFormer and C-JEPA to object centers.
For LPWM, the probe corrects the box center of each group from its features and keeps the same groups and matching.
An object is stationary if its ground-truth center stays within 1\,px of its position at the last observed frame.
It is involved in a collision if it takes part in a contact with another dynamic object that begins within the predicted frames.

\paragraph{Object dynamics on GS Physics.}
\label{sec:supp_gs_protocol}
All models are trained and evaluated on the $640\times480$ frames of one of the four cameras, the evaluation view.
Since the dataset does not specify a frame rate, we count horizons in frames, and every frame with 5 earlier and 10 later frames serves as a last observed frame.
The reference centers come from the multi-view stereo depth and per-object masks of GS Physics~\cite{kim2026gsphysics}.
Beyond the annotated frames, we extend these masks with the SAM~3 video tracker.
We fuse the 3D centroids of each object from the other three cameras and project them into the evaluation view, so the reference centers use neither the evaluation-view images nor the SAM~3 masks of \paper.
Objects are matched by center distance as on PHYRE, but a pair is a candidate only if the reference center lies inside the mask of the model's object.
For the slot-based models, the decoder readout gives lower errors than an MLP probe.
An object is moving if, within the 10 predicted frames, its reference center moves more than half of its size, the median square root of its mask area, from the last observed frame, and stationary otherwise.
The zero-velocity baseline~\cite{martinez2017human} keeps the last observed reference center, and the constant-velocity baseline~\cite{scholler2020constant} extrapolates it with the difference of the last two.
Since all slot-based baselines use the fine-tuned VideoSAUR (\cref{sec:supp_encoders}), the shared set contains the trajectories (objects at one last observed frame) that both \paper and VideoSAUR match.
These are the objects that the main paper describes as separated by both.
\paper matches 93\% of the reference trajectories, and the shared set keeps 63.3\% on Bowling and 58.6\% on Cube.

\section{Additional results on synthetic benchmarks}
\label{sec:supp_reasoning}

\subsection{Object dynamics on CLEVRER}
\label{sec:supp_clevrer_traj}
\label{sec:supp_dynamics}
\label{sec:supp_clevrer_mask}

\Cref{tab:clevrer_traj_ci} reports the trajectory errors at 10 and 40 steps on the shared set.
\paper has the lowest errors at both horizons, including the objects involved in collisions, and reading out the slot-based models with the MLP probe, which is fit to the reference centers, lowers most of their errors but does not change this conclusion.
The gap also holds for disp-ADE, which excludes the position error at the last observed frame (1.37 vs.\ at least 13.04\,px at 10 steps).
\Cref{fig:clevrer_traj_supp} shows examples over 40 steps, four times the training horizon: \paper follows the trajectories with and without collisions, whereas the slot-based models drift or underestimate the motion.

\par\kern3.5pt%
\subsection{Object dynamics on PHYRE}
\label{sec:supp_phyre_traj}

\Cref{tab:phyre_traj_ci} reports the errors on the shared set of the PHYRE test tasks; its upper block gives the results of the main paper.
\paper has the lowest ADE and FDE in both blocks, and the intervals of its ADE differences from every baseline exclude zero, as do those of its moving, stationary, and collision ADE differences in the upper block.
The smallest differences are against LPWM: $-1.83$\,px in the upper block and $-0.88$\,px in the lower block.
On moving objects, however, the intervals include zero for disp-ADE against SlotFormer and LPWM in the upper block and for both ADE and disp-ADE against the same two baselines in the lower block.
With the readouts of the main paper, \paper also has a lower ADE than each baseline on the objects that both models match (3.88 vs.\ 5.95 and 13.26\,px against SlotFormer and C-JEPA, and 3.89 vs.\ 5.92\,px against LPWM).
\Cref{fig:phyre_traj_supp} shows more examples: \paper follows the motion that the baselines underestimate (a), keeps stationary objects in place (c), and follows the change of direction of a falling ball (d).

\par\kern3.5pt
\subsection{Physical reasoning on ComPhy}
\label{sec:supp_comphy_vqa}

\Cref{tab:comphy_vqa} reports the per-question accuracy on ComPhy in both settings with the standard deviation over the three ALOE models.
In the +WM setting, \paper has the highest overall accuracy, 2.8 to 4.6 points above the baselines, and the highest predictive accuracy, 5.1 to 8.5 points above them; all these intervals exclude zero.
Its predictive accuracy rises by 5.1 points from Obs.\ to +WM, with an interval that excludes zero, while that of C-JEPA (V) does not.
In the Obs.\ setting, \paper is below C-JEPA (V) on these questions, so its +WM lead comes from the rollouts.
The overall accuracy changes little, since predicted states are used only for the predictive questions, 7.6\% of all questions.
Because the intervals omit the variation across ALOE models (\cref{sec:supp_stats}), we also compare single models: on predictive questions, every +WM ALOE model of \paper scores above every ALOE model in the other rows.

\begin{table}[t]
  \centering
  \small
  \setlength{\tabcolsep}{3pt}
  \caption{Per-question VQA accuracy (\%) on ComPhy, as the mean and sample standard deviation over three ALOE models. $^\dagger$Shared by the three SAVi-based models and averaged over all ALOE models trained on their identical inputs. Bold marks the best +WM result.}
  \label{tab:comphy_vqa}
  \begin{tabular*}{\linewidth}{@{\extracolsep{\fill}}llcccc@{}}
    \toprule
    \textbf{Model} & & \textbf{Overall} & \textbf{Fact.} & \textbf{Pred.} & \textbf{CF} \\
    \midrule
    SAVi-based$^\dagger$ & Obs. & 42.8{\scriptsize$\pm$0.4} & 47.6{\scriptsize$\pm$0.6} & 31.6{\scriptsize$\pm$1.7} & 40.4{\scriptsize$\pm$0.6} \\
    SlotFormer (S) & +WM & 42.3{\scriptsize$\pm$0.8} & 47.0{\scriptsize$\pm$1.0} & 29.9{\scriptsize$\pm$1.4} & 40.1{\scriptsize$\pm$1.6} \\
    OCVP-Seq (S) & +WM & 43.1{\scriptsize$\pm$0.7} & 47.8{\scriptsize$\pm$0.7} & 31.1{\scriptsize$\pm$0.9} & 41.1{\scriptsize$\pm$1.1} \\
    C-JEPA (S) & +WM & 42.3{\scriptsize$\pm$1.0} & 46.1{\scriptsize$\pm$1.1} & 32.8{\scriptsize$\pm$1.8} & 40.5{\scriptsize$\pm$1.5} \\
    \midrule
    C-JEPA (V) & Obs. & 44.3{\scriptsize$\pm$0.7} & 46.8{\scriptsize$\pm$0.6} & 34.9{\scriptsize$\pm$0.9} & 43.6{\scriptsize$\pm$0.8} \\
    C-JEPA (V) & +WM & 44.1{\scriptsize$\pm$0.2} & 46.9{\scriptsize$\pm$0.3} & 33.3{\scriptsize$\pm$1.6} & \textbf{43.4}{\scriptsize$\pm$0.3} \\
    \midrule
    \paper & Obs. & 46.6{\scriptsize$\pm$1.9} & 52.1{\scriptsize$\pm$2.2} & 33.3{\scriptsize$\pm$0.7} & 44.0{\scriptsize$\pm$2.8} \\
    \oursrow \textbf{\paper} & +WM & \textbf{46.9}{\scriptsize$\pm$1.3} & \textbf{52.6}{\scriptsize$\pm$0.9} & \textbf{38.4}{\scriptsize$\pm$2.6} & \textbf{43.4}{\scriptsize$\pm$1.4} \\
    \bottomrule
  \end{tabular*}
\end{table}

\par\kern3.5pt
\section{Real-world experiments}
\label{sec:supp_realworld}

\begin{table}[t]
  \centering
  \small
  \setlength{\tabcolsep}{1.5pt}
  \caption{Object decomposition (\%) on the GS Physics test sequences for Bowling (B) and Cube (C), with 24 slots for every slot encoder. Own, Miss., and Track.\ denote objects in a slot of their own, missed objects, and own-slot tracking, and $^{*}$marks the encoder of the slot-based baselines.}
  \label{tab:gs_decomp}
  \begin{tabular*}{\linewidth}{@{\extracolsep{\fill}}lcccccccc@{}}
    \toprule
    & \multicolumn{2}{c}{\textbf{Own} $\uparrow$} & \multicolumn{2}{c}{\textbf{Miss.} $\downarrow$} & \multicolumn{2}{c}{\textbf{mBO} $\uparrow$} & \multicolumn{2}{c}{\textbf{Track.} $\uparrow$} \\
    \cmidrule(lr){2-3} \cmidrule(lr){4-5} \cmidrule(lr){6-7} \cmidrule(lr){8-9}
    \textbf{Encoder} & B & C & B & C & B & C & B & C \\
    \midrule
    \multicolumn{9}{@{}l}{\textit{Trained from scratch}} \\
    SAVi & 38.8 & 27.4 & 18.2 & 18.5 & 1.9 & 2.3 & 10.0 & 5.1 \\
    VideoSAUR & 21.1 & 8.4 & 16.8 & 16.0 & 7.9 & 9.1 & 12.1 & 5.7 \\
    \midrule
    \multicolumn{9}{@{}l}{\textit{Pretrained, without fine-tuning}} \\
    SAVi & 13.4 & 14.2 & 1.4 & 22.6 & 5.6 & 7.3 & 4.2 & 4.1 \\
    VideoSAUR & 8.0 & 12.8 & 2.7 & 1.9 & 5.5 & 8.8 & 6.8 & 8.6 \\
    \midrule
    \multicolumn{9}{@{}l}{\textit{Fine-tuned on GS Physics}} \\
    SAVi & 4.2 & 0.2 & 21.3 & 99.8 & 5.4 & 0.2 & 3.5 & 0.1 \\
    VideoSAUR$^{*}$ & 26.5 & 31.6 & 0.2 & 0.1 & 14.7 & 19.0 & 20.8 & 24.1 \\
    \midrule
    \oursrow SAM~3 (\paper) & 89.5 & 90.4 & 1.8 & 0.4 & 90.8 & 90.4 & 85.0 & 74.1 \\
    \bottomrule
  \end{tabular*}
\end{table}

\renewcommand{\dblfloatpagefraction}{0.8}%
\begin{figure*}[p]
  \centering
  \includegraphics[height=0.89\textheight,keepaspectratio]{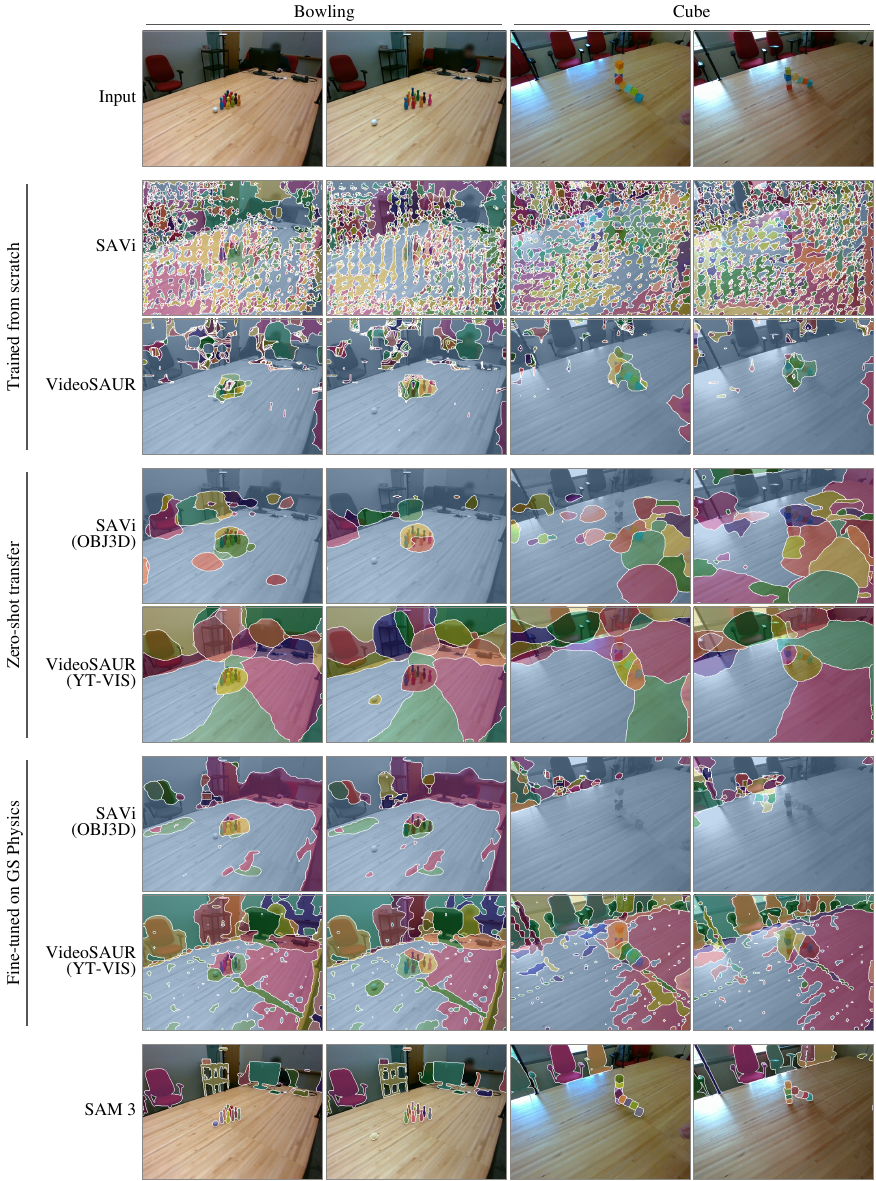}
  \caption{Object decomposition on full GS Physics test frames. Columns 1 and 3 show the scenes of \cref{fig:encoders_compare}, and columns 2 and 4 another test scene of each scenario. Below the inputs, rows show SAVi and VideoSAUR (24 slots) trained from scratch, pretrained without fine-tuning (zero-shot transfer), and fine-tuned on GS Physics, followed by all SAM~3 masks before the $K=24$ tracks of \paper are selected. Colors distinguish slots or masks, and the largest slot (typically the background) is desaturated blue. Faces are blurred.}
  \label{fig:gs_encoders_full}
\end{figure*}

\begin{figure*}[t]
  \centering
  \begingroup
  \small
  \captionof{table}{Paired differences in trajectory prediction errors (px) on the shared set of GS Physics (\cref{sec:supp_gs_protocol}), \paper minus each method of \cref{tab:gs_pred}, with 95\% confidence intervals. Negative values indicate lower errors for \paper.}
  \label{tab:gs_pred_diff}
  \resizebox{\textwidth}{!}{%
  \begin{tabular}{@{}llccccc@{}}
    \toprule
    \textbf{Scenario} & \textbf{Error} & vs.\ Zero velocity & vs.\ Constant velocity & vs.\ SlotFormer & vs.\ OCVP-Seq & vs.\ C-JEPA \\
    \midrule
    Bowling & Moving ADE & $-10.09$ [$-13.27$, $-7.55$] & $-7.65$ [$-9.97$, $-5.68$] & $-9.47$ [$-11.86$, $-7.64$] & $-7.42$ [$-9.37$, $-5.86$] & $-14.29$ [$-15.83$, $-12.96$] \\
    Bowling & Moving FDE & $-15.72$ [$-20.83$, $-11.57$] & $-17.69$ [$-22.54$, $-13.75$] & $-10.81$ [$-14.11$, $-8.17$] & $-8.55$ [$-12.81$, $-5.51$] & $-13.57$ [$-15.35$, $-11.71$] \\
    Bowling & Stationary EPE & $+0.80$ [$+0.64$, $+0.99$] & $-1.21$ [$-1.49$, $-0.96$] & $-6.00$ [$-6.59$, $-5.42$] & $-2.13$ [$-2.52$, $-1.75$] & $-10.98$ [$-11.73$, $-10.11$] \\
    \midrule
    Cube & Moving ADE & $-4.14$ [$-6.03$, $-2.45$] & $-11.89$ [$-13.66$, $-10.10$] & $-7.31$ [$-10.08$, $-4.71$] & $-6.14$ [$-8.40$, $-4.01$] & $-18.27$ [$-22.16$, $-14.20$] \\
    Cube & Moving FDE & $-8.06$ [$-11.53$, $-4.94$] & $-32.32$ [$-36.07$, $-28.21$] & $-6.88$ [$-11.24$, $-2.85$] & $-5.24$ [$-8.70$, $-2.08$] & $-16.56$ [$-21.45$, $-11.62$] \\
    Cube & Stationary EPE & $+1.23$ [$+0.91$, $+1.54$] & $-5.62$ [$-6.43$, $-4.88$] & $-9.33$ [$-10.09$, $-8.59$] & $-3.29$ [$-3.78$, $-2.80$] & $-16.44$ [$-17.85$, $-15.01$] \\
    \bottomrule
  \end{tabular}}
  \endgroup
  \par\vspace{8pt}%
  \includegraphics[width=0.85\textwidth]{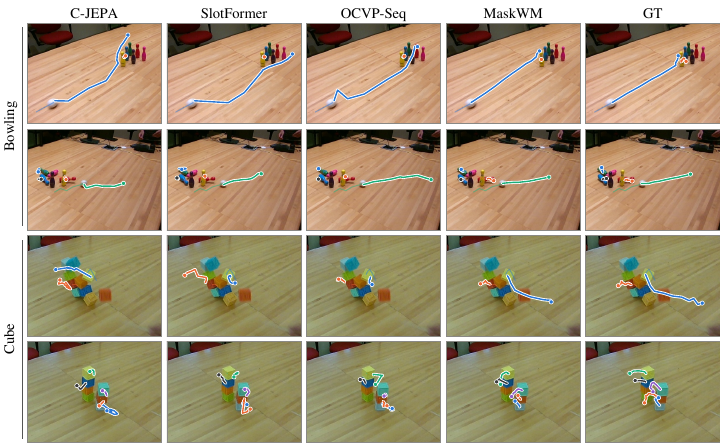}
  \par\vspace{2pt}
  \caption{Qualitative trajectory prediction on GS Physics. Each row shows one test window, two on Bowling and two on Cube. Predicted and reference (GT) object-center trajectories over the 10 predicted frames are overlaid on the last observed frame, faint lines show the GT over the observed frames, and dots mark the final positions. We selected windows in which \paper is close to the GT, and \cref{tab:gs_pred} reports all windows. Faces are blurred.}
  \label{fig:gs_rollout}
\end{figure*}

\subsection{Object encoder comparison}
\label{sec:supp_encoders}

\Cref{tab:gs_decomp} and \cref{fig:gs_encoders_full} compare the SAM~3 masks of \paper with SAVi and VideoSAUR (24 slots each) in three settings: trained from scratch on GS Physics, pretrained without fine-tuning, and fine-tuned on GS Physics.

\paragraph{Encoders.}
The fine-tuned VideoSAUR starts from the checkpoint pretrained on YouTube-VIS~\cite{yang2019youtubevis} with a DINOv2~\cite{oquab2024dinov2} ViT-B/14 backbone, and the fine-tuned SAVi from the SAVi checkpoint released with OCVP-Seq~\cite{villarcorrales2023ocvp} for OBJ3D~\cite{lin2020gswm}.
We fine-tune both with their official recipes and select the checkpoint by the lowest loss on the held-out training sequences, without ground-truth masks.
The encoders trained from scratch also follow their official recipes, and VideoSAUR then uses the smaller DINOv2 ViT-S/14 backbone.
Without fine-tuning, the pretrained ViT-B/14 VideoSAUR separates few objects (\cref{tab:gs_decomp}), so its separation after fine-tuning does not come from the larger backbone alone.

\paragraph{Decomposition measures.}
Each pixel goes to the slot with the highest decoded mask value, and the largest slot of each frame is the background.
We test the reference object centers on all test frames.
An object is in a slot of its own if its center lies in a non-background slot (or a SAM~3 mask) that contains no other reference center.
It is missed if its center lies in the background slot or in no mask.
Own-slot tracking is the fraction of an object's visible frames in which it is in a slot of its own that is also the slot containing its center in the largest number of these frames.
The mean best overlap (mBO) is the IoU between each reference mask and its best-overlapping slot, averaged over objects and the frames with reference segmentations.

\paragraph{Choice of the baseline encoder.}
We use the fine-tuned VideoSAUR for all slot-based baselines, since among the slot encoders it has the highest own-slot tracking in both scenarios and misses the fewest objects.
We did not use trajectory errors for this choice, and no setting of \paper depends on these measures.
SAVi trained from scratch keeps more Bowling objects in their own slots, but its slots do not follow object shapes and rarely stay on one object.\looseness=-1 %

\subsection{Trajectory prediction}
\label{sec:supp_gs_traj}

\begin{table*}[t]
  \centering
  \small
  \caption{Geometry representation ablation on CLEVRER. Errors are in pixels, and brackets show 95\% confidence intervals of the increase in ADE@10 over the full geometry.}
  \label{tab:geometry_ablation}
  \begin{tabular}{@{}lcccccc@{}}
    \toprule
    \textbf{Geometry input} & \textbf{Dim.} & ADE@10 $\downarrow$ & FDE@10 $\downarrow$ & ADE@40 $\downarrow$ & FDE@40 $\downarrow$ & $\Delta$ADE@10 \\
    \midrule
    None (predicted from appearance) & 0 & 5.071 & 7.654 & 20.99 & 44.62 & +3.515 [+3.488, +3.543] \\
    Center & 2 & 1.710 & 3.087 & 14.10 & 32.60 & +0.154 [+0.148, +0.161] \\
    Center + size & 3 & 1.635 & 2.963 & 13.88 & 32.26 & +0.079 [+0.073, +0.086] \\
    Center + size + BBox & 5 & 1.594 & 2.895 & 13.72 & 31.99 & +0.039 [+0.033, +0.045] \\
    \midrule
    \oursrow \textbf{Center + size + shape (full)} & 5 & \textbf{1.556} & \textbf{2.796} & \textbf{13.45} & \textbf{31.36} & -- \\
    \bottomrule
  \end{tabular}
  \vspace{10pt}
  \caption{Input component ablation on CLEVRER. Errors are in pixels, and VQA accuracies (\%) are computed per question.}
  \label{tab:input_ablation}
  \begin{tabular}{@{}lccccccc@{}}
    \toprule
    \textbf{Input} & ADE@10 $\downarrow$ & ADE@40 $\downarrow$ & \textbf{Overall} & \textbf{Desc.} & \textbf{Expl.} & \textbf{Pred.} & \textbf{CF} \\
    \midrule
    Geometry only & 1.596 & 13.91 & 47.93 & 55.74 & 33.95 & 41.87 & 16.90 \\
    Appearance only & -- & -- & 86.57 & 90.68 & 87.90 & 87.08 & 61.01 \\
    \midrule
    \oursrow \textbf{Geometry + appearance} & \textbf{1.556} & \textbf{13.45} & \textbf{91.54} & \textbf{94.31} & \textbf{94.00} & \textbf{93.90} & \textbf{72.11} \\
    \bottomrule
  \end{tabular}
\end{table*}

\Cref{tab:gs_pred_diff} reports the paired differences between \paper and each method in \cref{tab:gs_pred}, under the protocol of \cref{sec:supp_gs_protocol}.
\paper has a lower moving ADE and FDE than every method in both scenarios, with intervals that exclude zero.
On Cube, no slot-based baseline has a lower moving ADE than the zero-velocity baseline.
On stationary objects, only the zero-velocity baseline has a lower EPE, by 0.80\,px on Bowling and 1.23\,px on Cube.
This subset is defined by a small reference displacement, and the EPE of this baseline equals the mean reference displacement, since it predicts no motion.
Since a VideoSAUR slot that covers several objects is still matched to one of them, we also evaluate the trajectories whose VideoSAUR slot contains no other object (60.1\% of the moving trajectories on Bowling and 40.8\% on Cube); on them, \paper still has the lowest moving ADE of all methods.
Its moving ADE is 11.5 and 27.2\,px on Bowling and Cube, compared with 19.8 and 32.9\,px for OCVP-Seq, the best slot-based baseline, and 22.1 and 30.8\,px for the better of the zero- and constant-velocity baselines.
\Cref{fig:gs_rollout} shows example rollouts.

\section{Ablation studies and robustness analysis}
\label{sec:supp_ablation}

Like the ablations in \cref{tab:geometry} of the main paper, the analyses in this section are on CLEVRER unless otherwise noted and use all objects matched by \paper rather than the shared set (\cref{sec:supp_dyn_eval}).

\subsection{Geometry and input components}
\label{sec:supp_geometry_ablation}
\label{sec:supp_input_ablation}

\Cref{tab:geometry_ablation} extends \cref{tab:geometry} of the main paper with a BBox variant, FDE, and 95\% confidence intervals.
The full geometry gives the lowest ADE and FDE at both horizons, and the intervals of its ADE@10 differences from every variant exclude zero.
The None variant has no geometry inputs but is still trained to predict the geometry, which it infers from the appearance features.
The BBox variant adds the log width and log height of the mask's axis-aligned bounding box to the center and size.
\Cref{tab:input_ablation} gives the full results of removing geometry or appearance.
Geometry complements appearance: adding it raises the accuracy of every question type by 3.6 to 11.1 points, most on counterfactual questions.
The appearance-only variant uses no geometry: its predictor is trained from scratch with only the appearance loss, and ALOE takes only the appearance features.
Unlike None, it predicts no geometry or trajectories.

\subsection{Shared appearance features}
\label{sec:supp_vfm}

The VFM variants in \cref{tab:vfm_vqa} share the appearance input of \paper: instead of SAVi slots, they take the 128-dimensional appearance features of its $K=12$ slots, without geometry.
They keep the predictor architectures and optimizers of SlotFormer, OCVP-Seq, and C-JEPA (\cref{tab:clevrer_baseline_config}) and are trained only with the mean squared error between the predicted and target features, since no decoder maps these features back to images.
SlotFormer (VFM) uses the training-window filter of SlotFormer (\cref{sec:supp_baselines}); without it, its overall accuracy is 86.11\% instead of 86.54\%.
The appearance-only variant of \paper (86.57\%, \cref{tab:input_ablation}) is on par with these baselines, and adding geometry raises its accuracy to 91.54\%.

\subsection{Perception sensitivity}
\label{sec:supp_perception_sensitivity}

\begin{table*}[t]
  \centering
  \small
  \caption{Trajectory prediction errors (px) on CLEVRER when the masks of the observed frames are perturbed. The mild and moderate levels have mean IoUs of 0.90 and 0.80 with the unperturbed SAM~3 masks, and brackets show 95\% confidence intervals of the increase over the clean masks.}
  \label{tab:mask_perturbation}
  \begin{tabular}{@{}llcccc@{}}
    \toprule
    \textbf{Perturbation} & \textbf{Level} & ADE@10 $\downarrow$ & $\Delta$ADE@10 & ADE@40 $\downarrow$ & $\Delta$ADE@40 \\
    \midrule
    Clean & -- & 1.556 & -- & 13.45 & -- \\
    \midrule
    \multirow{2}{*}{Erosion} & Mild & 1.655 & +0.099 [+0.097, +0.101] & 13.74 & +0.29 [+0.26, +0.32] \\
     & Moderate & 1.872 & +0.316 [+0.311, +0.321] & 14.45 & +1.01 [+0.95, +1.05] \\
    \midrule
    \multirow{2}{*}{Dilation} & Mild & 1.658 & +0.102 [+0.100, +0.105] & 13.77 & +0.33 [+0.30, +0.35] \\
     & Moderate & 1.941 & +0.385 [+0.380, +0.391] & 14.73 & +1.28 [+1.23, +1.34] \\
    \midrule
    \multirow{2}{*}{Boundary noise} & Mild & 2.489 & +0.933 [+0.930, +0.936] & 15.20 & +1.75 [+1.71, +1.79] \\
     & Moderate & 4.077 & +2.521 [+2.515, +2.528] & 18.82 & +5.38 [+5.30, +5.45] \\
    \bottomrule
  \end{tabular}
\end{table*}

\paragraph{Tracking hyperparameters.}
We evaluate the tracker on PHYRE episodes at 12 FPS and at 1 FPS, the frame rate of the predictor inputs, varying one hyperparameter of \cref{sec:supp_tracking} at a time.
At 12 FPS, the identity F1 score (IDF1)~\cite{ristani2016idf1} stays between 95.35\% and 95.62\% for every setting, since objects move little between frames.
At 1 FPS, removing the cost $b$ of \cref{eq:track_cost} from both the eligibility condition and the matching cost lowers IDF1 from 95.77\% to 88.35\%, so the tracker needs this cost at 1 FPS.
At this frame rate, IDF1 stays flat for $\tau\ge0.3$, which includes the default of 0.4, and the other settings change it by at most 0.2 points, except $w_p=2$ (91.22\%).

\paragraph{Number of PCA components.}
The main paper projects the appearance feature onto $D_f$ principal components to reduce the number of components predicted at each rollout step.
We compare $D_f=64$, 128, and 256 with the 384-dimensional DINOv3 features without PCA, standardized per dimension, scaling $\lambda_f$ so that the weighted initial appearance loss matches that for $D_f=128$.
$D_f=64$ and 128 give the same ADE@10 of 1.556\,px, while $D_f=256$ and the features without PCA increase it by 0.04 and 0.36\,px, so the projection does not hurt trajectory prediction.
At the same error, $D_f=128$ keeps more of the feature variance than $D_f=64$.

\paragraph{Confidence threshold.}
Raising the confidence threshold of SAM~3 from the default of 0.5 up to 0.9, without retraining the predictor, changes the errors little.
It removes at most 1.25\% of the masks kept at 0.5 and increases ADE@10 and ADE@40 by at most 1.7\% and 2.3\% on the trajectories matched at every threshold.
Only at 0.95, which removes 10\% of these masks, do the errors increase markedly, by 36\% and 22\%.

\paragraph{Mask perturbations.}
\label{sec:mask_perturbation}
\Cref{tab:mask_perturbation} perturbs the SAM~3 masks of the observed frames, independently for each object and frame, by erosion, dilation, or boundary noise at a mild (IoU 0.9) and a moderate (IoU 0.8) level.
We recompute the geometry and appearance features from the perturbed masks and roll out the same predictor, keeping the tracks and the evaluation as in the clean setting.
Erosion and dilation increase ADE@10 and ADE@40 by at most 25\% and 10\%, whereas boundary noise increases them by up to 162\% and 40\%.
Perturbing one component of the clean tokens at a time shows that the object centers cause most of the increase under boundary noise.
\paper is thus less sensitive to the tested erosion and dilation than to boundary noise, which shifts the object centers from frame to frame.

\begin{figure}[t]
  \centering
  \includegraphics[width=\linewidth]{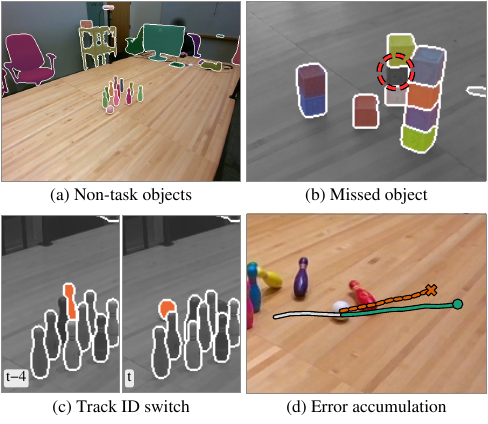}
  \caption{Limitations on GS Physics. (a) With the generic prompt, SAM~3 also segments objects outside the task, such as chairs and a monitor. (b) SAM~3 misses a cube (red circle). (c) A track (orange) switches from a pin (frame $t-4$) to the ball (frame $t$) within the observed frames. (d) The prediction (orange, dashed) follows the reference (green) at first and drifts away later, and the white line shows the observed path. Faces are blurred.}
  \label{fig:gs_failure}
  \vspace{-7pt}%
\end{figure}

\section{Computational efficiency}
\label{sec:supp_efficiency}
\label{sec:supp_complexity}

Excluding the input encoders and decoders, a 10-step prediction on PHYRE requires 3.42 GFLOPs for the predictor of \paper (2.37M parameters), 6.27 for SlotFormer (6.39M), 5,508 for LPWM including its latent action module (99.45M), and 0.96 for C-JEPA (3.59M), which predicts all 10 steps in one forward pass.
The perception models of \paper run only on the 6 observed frames, at 4,448 GFLOPs per frame for SAM~3 and 12.49 for DINOv3.

\paragraph{Inference time.}
\label{sec:supp_latency}
\Cref{fig:latency} uses 125 samples of the PHYRE development tasks and compares the models that predict one step at a time as the rollout length varies, so it omits C-JEPA.
For timing, \paper uses an optimized SAM~3 pipeline with the same weights and settings, which gives a PHYRE test ADE of 3.880\,px, compared with 3.890\,px for the original pipeline used for all accuracy results.
The optimized pipeline lowers the 40-step end-to-end time from 1,101.8 to 706.8\,ms, both below the 3,824\,ms of LPWM, and SAM~3 takes 82\% of the optimized time.

\section{Limitations}
\label{sec:supp_qualitative}
\label{sec:supp_failures}

\paragraph{Perception and tracking.}
\paper relies on frozen perception models and predicts only the objects that it tracks at the last observed frame, so an object that SAM~3 misses there, or whose track is not matched, is neither rolled out nor evaluated (\cref{fig:gs_failure}b).
Such objects, together with those beyond the $K=12$ slots on PHYRE, are fewer than 0.1\% of the reference objects on CLEVRER and 0.7\% on PHYRE.
On GS Physics, \paper matches 93\% of the reference trajectories.
Without re-identification, an object that reappears after its track ends becomes a new object, and a track can switch to another object, which the predictor sees as a sudden motion (\cref{fig:gs_failure}c).
The generic prompt also makes SAM~3 segment objects outside the task (\cref{fig:gs_failure}a).
Only 43\% of the per-frame masks in the $K=24$ slots on Bowling and 57\% on Cube belong to task objects, and the others are excluded from the trajectory errors but occupy slots.

\paragraph{State, dynamics, and cost.}
The 2D state does not represent depth, 3D orientation, or fine deformation, and the deterministic predictor cannot represent several possible futures and accumulates errors over long rollouts (\cref{fig:gs_failure}d).
SAM~3 dominates the end-to-end time (\cref{sec:supp_latency}); lighter perception models could reduce this cost.

\end{document}